\pdfoutput=1
\documentclass{article}

\usepackage[preprint]{icml2026}

\usepackage[utf8]{inputenc}
\usepackage[T1]{fontenc}
\usepackage{amsmath,amssymb,amsfonts}
\usepackage{booktabs}
\usepackage{array}
\usepackage{multirow}
\usepackage{graphicx}
\usepackage{microtype}
\usepackage{pifont}
\usepackage{xcolor}
\usepackage{colortbl}

\definecolor{engineFirst}{HTML}{EDEAE6}
\definecolor{engineOurFirst}{HTML}{FCE4D4}
\definecolor{engineOrange}{HTML}{C94E0E}
\newcommand{\rankfirst}[1]{\cellcolor{engineFirst}\textbf{#1}}
\newcommand{\ourscore}[1]{\textcolor{engineOrange}{#1}}
\newcommand{\ourbest}[1]{\cellcolor{engineOurFirst}\textcolor{engineOrange}{\textbf{#1}}}
\newcommand{\tabgroup}[2]{\addlinespace[2pt]\multicolumn{#1}{@{}l}{\textcolor{black!55}{\scriptsize\scshape #2}}\\\addlinespace[0.8pt]}
\hypersetup{
  pdftitle={Decoupling High-Frequency Kinematics from Open-Vocabulary Semantics for Egocentric Temporal Action Captioning},
  pdfauthor={Bingxi Liu, Hong Zhang},
  pdfkeywords={Egocentric Video Understanding, Temporal Action Captioning, Embodied AI Data Engine, Vision-Language Models, Self-Supervised Video World Models}
}

\icmltitlerunning{Ego-chunking: Decoupling High-Frequency Kinematics from Open-Vocabulary Semantics}

\begin{document}

\twocolumn[
\icmltitle{Decoupling High-Frequency Kinematics from Open-Vocabulary Semantics\\
for Egocentric Temporal Action Captioning}

\begin{icmlauthorlist}
\icmlauthor{Bingxi Liu}{1,2}\quad
\icmlauthor{Hong Zhang}{1}
\end{icmlauthorlist}

\begin{icmlaffiliationlist}
\textsuperscript{1}Southern University of Science and Technology (SUSTech)\qquad
\textsuperscript{2}EngineAI
\end{icmlaffiliationlist}

\icmlkeywords{Egocentric Video Understanding, Temporal Action Captioning, Embodied AI Data Engine, Vision-Language Models, Self-Supervised Video World Models}
\vskip 0.01in
]

\printAffiliationsAndNotice{}

\begin{abstract}
Generalist robotics policies depend on timestamped, non-overlapping action labels across large corpora of untrimmed manipulation video. Turning raw egocentric streams into policy-ready supervision requires both sub-second temporal partitioning and structured open-vocabulary semantics. Existing paradigms fail to deliver both. Closed-set temporal detectors localize accurately at high frame rates but rely on fixed taxonomies and overlapping proposals. Autoregressive vision-language segmenters unlock open vocabularies but face a fundamental sampling--topology dilemma: sliding-window decoding causes cross-window overlap and heavy compute, whereas frame-budgeted single-pass decoding forces temporal downsampling that aliases brief contacts. Our key insight is that kinematic boundary perception and semantic annotation operate at incompatible temporal frequencies and inductive biases, and should be decoupled. We introduce \textbf{Ego-chunking}, which factorizes the task into a high-frequency, class-agnostic visual-kinematic partitioner (1B) and a low-frequency, interval-conditioned semantic annotator. The partitioner selectively adapts the upper layers of a self-supervised video world model via identity-preserving spatial attention pooling, combines multiscale proposals with explicit temporal-difference cues, and enforces exact zero-overlap timelines through overlap-tolerant dynamic programming. Conditioned on these locked intervals, a vision-language model annotates all segments jointly from sparse global context without boundary drift. Across 3,804 test episodes spanning unseen tasks, multi-scene transfer, and the public WGO-Bench robotics benchmark, Ego-chunking guarantees $0.0\%$ overlap while outperforming 9B autoregressive baselines (FLORA and EgoCaptioner) by nearly 40 percentage points on unseen-task segment F1 at $2.4\times$ higher speed. With \emph{zero robot training data}, Ego-chunking reaches $57.2\%$ segmentation F1@0.75 on WGO-Bench---surpassing FLORA ($50.3\%$), GPT-6 Astra ($46.0\%$), and Refiner ($42.0\%$)---and achieves $37.4\%$ joint semantic F1, outperforming FLORA ($34.5\%$) and all evaluated open-weight models while trailing only GPT-6 Astra ($39.0\%$).
\end{abstract}

\section{Introduction}
\label{sec:intro}

Robotics foundation models increasingly train on heterogeneous corpora of human and robot manipulation \citep{bjorck2025gr00t,intelligence2025pi05,kareer2024egomimic}. High-quality temporal labels are essential across these datasets: timestamped action captions support language-conditioned pretraining, mixture balancing, and human-to-robot transfer \citep{damen2022epickitchens,grauman2022ego4d,assran2025vjepa2}. Yet raw wearable streams last tens of seconds to minutes of chained interactions flanked by idle motion \citep{leng2026flora}. Converting them into reusable demonstrations requires both a \emph{valid temporal partition}---strictly non-overlapping atomic intervals with idle margins trimmed---and \emph{structured open-vocabulary semantics} (verb, description, interacting hand, and object).

Existing paradigms struggle to satisfy both requirements simultaneously (Table~\ref{tab:paradigm}). Closed-set detectors such as ActionFormer \citep{zhang2022actionformer}, TriDet \citep{shi2023tridet}, AdaTAD \citep{liu2024adatad}, and OpenTAD \citep{liu2025opentad} localize accurately at high frame rates, but assume fixed taxonomies and overlapping proposals. Framewise segmentation models \citep{farha2019mstcn,yi2021asformer,liu2023diffact} yield disjoint timelines only over narrow label sets, while event boundary detectors \citep{shou2021gebd} omit span trimming and semantics. Frontier vision-language models \citep{bai2025qwen25vl,qwen2026qwen4,openai2026gpt6astra} offer strong open-vocabulary reasoning, yet sparse frame budgets alias brief contacts and frontier API pipelines remain costly at pretraining scale \citep{leng2026flora}.

Recent robotics data engines fine-tune open-weight vision-language models to decode timestamped boundaries autoregressively \citep{ren2024timechat,huang2024vtimellm,leng2026flora,tang2026egocaptioner}, exposing a \emph{sampling--topology dilemma}. Sliding-window models such as FLORA \citep{leng2026flora} process short overlapping clips to retain local detail, but stitching window outputs incurs heavy compute and \emph{topological fragmentation}, leaving frequent overlaps and weak high-IoU localization. Conversely, single-pass models such as EgoCaptioner \citep{tang2026egocaptioner} avoid cross-window overlap by encoding full episodes jointly, yet a fixed frame budget forces temporal downsampling on long streams, aliasing brief contacts and collapsing strict boundary F1.

\begin{figure*}[t]
    \centering
    \includegraphics[width=0.98\textwidth]{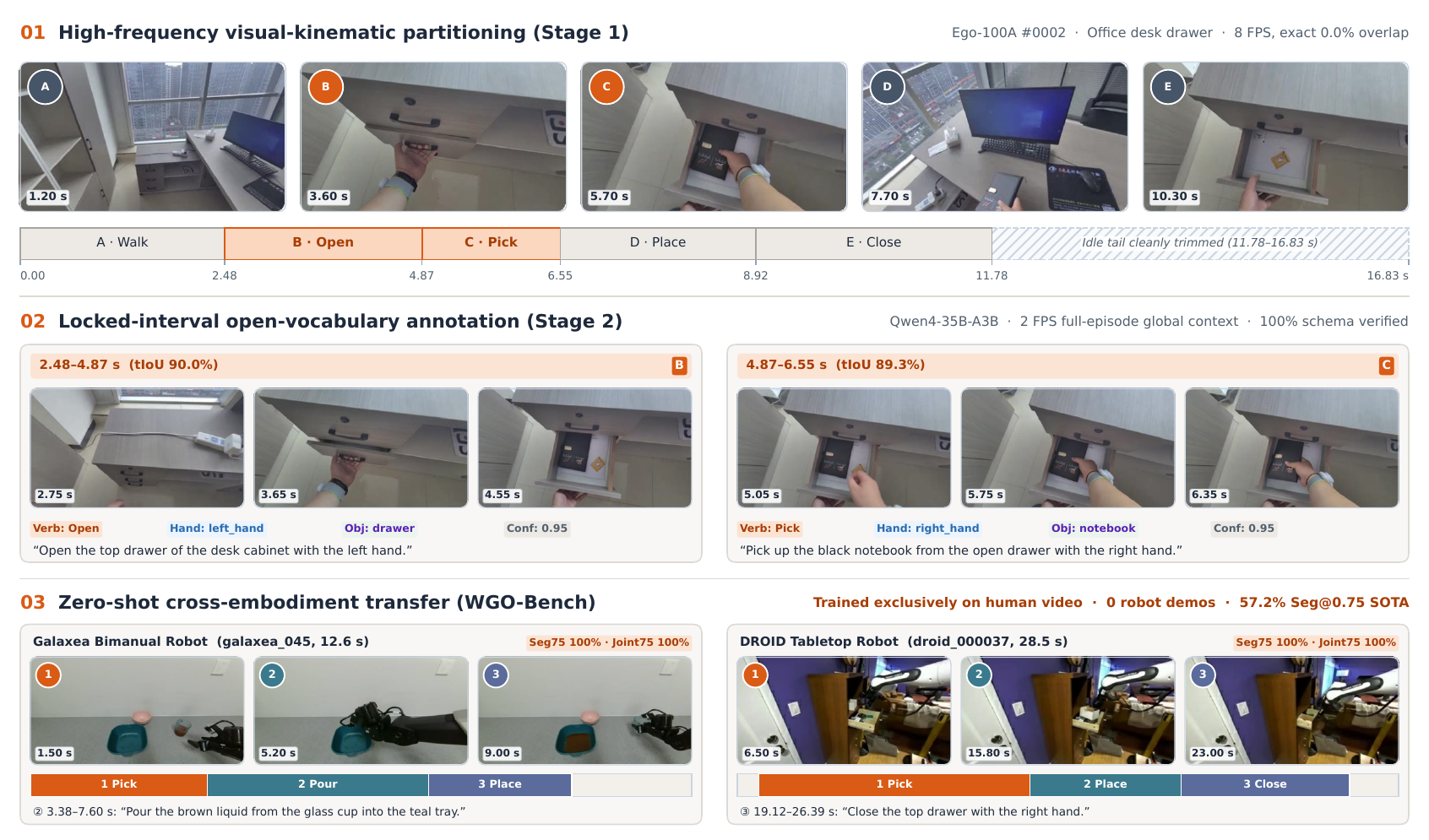}
    \vspace{-6pt}
    \caption{\textbf{Ego-chunking capabilities across human and robot manipulation.} \textbf{(01)} Stage~1 partitions untrimmed high-rate streams into strictly non-overlapping intervals with idle tails trimmed (Ego-100A \texttt{\#0002}, $8$\,FPS, exact $0.0\%$ overlap). \textbf{(02)} Stage~2 labels all locked intervals jointly from sparse global context with verified structured tuples. \textbf{(03)} Trained solely on human video (\emph{zero robot demonstrations}), Ego-chunking transfers zero-shot to bimanual (Galaxea) and tabletop (DROID) robots on WGO-Bench.}
    \label{fig:teaser}
    \vspace{-6pt}
\end{figure*}

Our central insight is that these trade-offs arise from forcing one model family onto two sub-problems with mismatched temporal frequencies. Identifying \emph{when} an atomic manipulation starts or ends---fingertip contact, lift, or release---is a \emph{high-frequency visual-kinematic problem} that demands dense spatio-temporal resolution but is \emph{class-agnostic}. Describing \emph{what} occurs inside each interval is a \emph{low-frequency semantic problem}: once boundaries are fixed, sparse global episode context suffices to track object identity and assign rich open-vocabulary labels.

Guided by this observation, we present \textbf{Ego-chunking} (Figures~\ref{fig:teaser} and~\ref{fig:arch}), which factorizes partitioning and semantic annotation into two specialized stages:
\begin{itemize}\setlength{\itemsep}{1.5pt}\setlength{\topsep}{1.5pt}
    \item \textbf{Visual-kinematic partitioning (Stage~1).} We build a compact 1B class-agnostic partitioner atop a self-supervised video world model \citep{vjepa21_2026}. Lower blocks remain frozen to preserve general motion priors, while upper blocks adapt jointly with an \emph{identity-preserving residual spatial attention pooling} gate that concentrates on localized hand-object contacts. A dual-branch temporal pyramid pairs multiscale interval proposals with explicit temporal-difference change-point modeling regularized by boundary-aware contrastive learning. Finally, \emph{overlap-tolerant dynamic programming} guarantees strictly disjoint partitions with a single scalar granularity prior $\gamma$ for zero-retraining density control.
    \item \textbf{Interval-conditioned semantic annotation (Stage~2).} Given the locked partition $\mathcal{P}$, an open-vocabulary vision-language model \citep{qwen2026qwen4} encodes the full episode once at low frame rate and annotates all $K$ segments jointly. Global context maintains cross-step object persistence without boundary drift, while deterministic structural verification enforces valid action tuples.
\end{itemize}

We evaluate Ego-chunking across 3,804 test episodes spanning unseen manipulation tasks (Gold-49k), zero-shot dense and multi-scene transfer (Ego-100C and Ego-100A), and public WGO-Bench against ten frontier models and five pipelines. Our contributions are threefold:
(1) \emph{Formulation:} We identify the sampling--topology dilemma of autoregressive segmenters and factorize partitioning and captioning by temporal frequency over the zero-overlap manifold.
(2) \emph{Method:} We present Ego-chunking, combining selective upper-layer world-model adaptation, identity-preserving spatial pooling, dual-branch proposal-and-difference modeling, overlap-tolerant dynamic programming, and locked-interval global captioning.
(3) \emph{Findings:} Ego-chunking enforces $0.0\%$ overlap, beats 9B baselines by $+39.6$--$42.4$ points on unseen Avg Seg-F1 at $2.4\times$ speed, and sets a new WGO-Bench segmentation state of the art ($57.2\%$) with zero robot training data.

\section{Related Work}
\label{sec:related}

We position Ego-chunking relative to four lines of work, comparing temporal precision, semantic openness, and partition topology in Table~\ref{tab:paradigm}.

\begin{table*}[t]
\centering
\caption{\textbf{Paradigm comparison for untrimmed egocentric video partitioning and annotation.} Existing families trade temporal precision and disjoint topology against semantic openness. \textbf{Ego-chunking} resolves this trade-off for single-track non-overlapping subtask partitioning ($3$--$10$\,s spans, as in WGO-Bench and FLORA) via frequency-decoupled factorization; concurrent multi-track dexterous primitive annotation ($0.6$\,s scale; EgoActionBench, \citealp{shen2026egoactionbench}) represents a complementary regime.}
\label{tab:paradigm}
\vspace{2pt}
\footnotesize
\renewcommand{\arraystretch}{0.90}
\setlength{\tabcolsep}{4.5pt}
\resizebox{\textwidth}{!}{%
\begin{tabular}{@{}lcccccc@{}}
\toprule
\textbf{Paradigm and representative systems} & \textbf{Open-vocab} & \textbf{Visual sampling} & \textbf{Zero-overlap} & \textbf{Structured} & \textbf{Unseen-task} & \textbf{Partitioner} \\
 & \textbf{semantics} & \textbf{regime} & \textbf{guarantee} & \textbf{semantics} & \textbf{transfer} & \textbf{scale / speed} \\
\midrule
\textbf{Closed-set TAD / TAS} & \multirow{2}{*}{\textcolor{black!45}{\ding{55}}} & High-rate & TAD: \textcolor{black!45}{\ding{55}} (Soft-NMS) & \multirow{2}{*}{\textcolor{black!45}{\ding{55}}} & Closed & Compact \\
{\scriptsize ActionFormer, TriDet, AdaTAD, OpenTAD, DiffAct} & & (4--30\,FPS) & TAS: \textcolor{engineOrange}{\ding{51}} (framewise) & & taxonomy & (0.1--1B) \\
\addlinespace[2pt]
\textbf{General / grounded video VLMs} & \multirow{2}{*}{\textcolor{engineOrange}{\ding{51}}} & Sparse / aliased & \multirow{2}{*}{\textcolor{black!45}{\ding{55}} (unconstrained)} & Prompt-only & Strong sem.\ / & Large / \\
{\scriptsize GPT-6 Astra, Gemini 3.8, Qwen4, TimeChat, Refiner} & & (1--2\,FPS budget) & & (drift-prone) & weak bounds & slow / costly \\
\addlinespace[2pt]
\textbf{Autoregressive VLM segmenters} & \multirow{2}{*}{\textcolor{engineOrange}{\ding{51}}} & Windowed or capped & FLORA / EgoAction: \textcolor{black!45}{\ding{55}} (ov./3-track) & Free-text & Moderate / & Heavy (4--9B) \\
{\scriptsize FLORA; EgoCaptioner; EgoAction-Qwen3-VL-4B / LLaVA-OV-2-8B} & & (low-res / throttled) & EgoCaptioner: \textcolor{engineOrange}{\ding{51}} (0\% ov.) & phrase / prose & weak high-IoU & 1.8--4.0$\times$ RT \\
\midrule
\rowcolor{engineOurFirst!65}\textbf{Frequency-decoupled factorization (Ours)} & & \textbf{High-rate} ($8$\,FPS) + & \textbf{\textcolor{engineOrange}{\ding{51}} (exact 0.0\%} & \textbf{\textcolor{engineOrange}{\ding{51}} (verified} & \textbf{Strong} & \textbf{Compact (1B)} \\
\rowcolor{engineOurFirst!65}{\scriptsize \textbf{Ego-chunking}: visual partitioner + locked VLM} & \multirow{-2}{*}{\textcolor{engineOrange}{\ding{51}}} & \textbf{sparse} ($2$\,FPS) global & \textbf{by construction)} & \textbf{action tuple)} & (zero-prior) & \textbf{$\sim$9.5$\times$ RT} \\
\bottomrule
\end{tabular}%
}
\vspace{-6pt}
\end{table*}

\textbf{Closed-set temporal localization.} Anchor-free detectors---ActionFormer \citep{zhang2022actionformer}, TriDet \citep{shi2023tridet}, AdaTAD \citep{liu2024adatad}, and OpenTAD \citep{liu2025opentad}---pair multiscale temporal pyramids with Focal \citep{lin2017focal} and Distance-IoU \citep{zheng2020diou} objectives for high-frequency regression, but rely on closed taxonomies and overlapping Soft-NMS proposals \citep{bodla2017softnms}. Framewise segmentation \citep{farha2019mstcn,yi2021asformer,liu2023diffact} enforces disjoint timelines only over narrow label sets, while event boundary detection \citep{shou2021gebd} omits span trimming and semantics. Ego-chunking retains high-frequency multiscale and change-point priors in a class-agnostic, strictly zero-overlap partitioner.

\textbf{Robotics data engines and VLM pipelines.} Automated annotation pipelines such as Refiner \citep{macrodata2026refiner} and LeRobot annotate \citep{lerobot2026v060} compose frontier VLMs---GPT-6 Astra \citep{openai2026gpt6astra}, Gemini 3.8 Flash \citep{google2026gemini38flash}, and Claude Opus 5 \citep{anthropic2026claudeopus5}---with multi-stage prompts, while Pegasus 1.5 \citep{twelvelabs2026pegasus15} and grounded MLLMs \citep{ren2024timechat,huang2024vtimellm,bai2025qwen25vl,qwen2026qwen4} predict timestamps directly. These systems produce strong captions but remain costly at pretraining scale and weak at strict temporal IoU. Ego-chunking removes boundary regression from the language model, confining it to single-pass labeling over locked intervals.

\textbf{Autoregressive VLM segmenters.} Closest to us are RL-trained open-weight segmenters. FLORA \citep{leng2026flora} decodes 16\,s overlapping windows with Qwen3.5-9B before 27B contextual captioning, cutting costs below frontier APIs but introducing $9$--$12\%$ overlap and brittle high-IoU localization. EgoCaptioner \citep{tang2026egocaptioner} decodes whole videos in one pass under a 240-frame cap to avoid overlap, yet downsampling aliases brief contacts on long streams. Concurrent with our work, EgoActionBench \citep{shen2026egoactionbench} introduces a dense action-captioning benchmark ($0.60$\,s median, $29.2$ actions/episode across concurrent left-, right-, and both-hand tracks) together with SFT+RL baselines \textbf{EgoAction-Qwen3-VL-4B} and \textbf{EgoAction-LLaVA-OV-2-8B}. Crucially, the two settings address complementary regimes: WGO-Bench, FLORA, and Ego-chunking target \emph{single-track, strictly non-overlapping subtask partitioning} ($3$--$10$\,s spans) for VLA policy data engines, whereas EgoActionBench targets \emph{concurrent multi-track dexterous motion primitives} ($0.6$\,s scale). Within the single-track subtask regime, Ego-chunking replaces autoregressive boundary generation with a compact 1B visual-kinematic partitioner.

\textbf{Self-supervised video world models.} V-JEPA~2 \citep{assran2025vjepa2} and V-JEPA~2.1 \citep{vjepa21_2026} learn dense spatio-temporal representations suited to physical interaction. Freezing lower blocks while selectively adapting upper blocks with an identity-preserving spatial attention gate sharpens fingertip contact localization without eroding cross-embodiment transfer.

\section{Methodology}
\label{sec:method}

\begin{figure*}[t]
    \centering
    \includegraphics[width=0.98\textwidth]{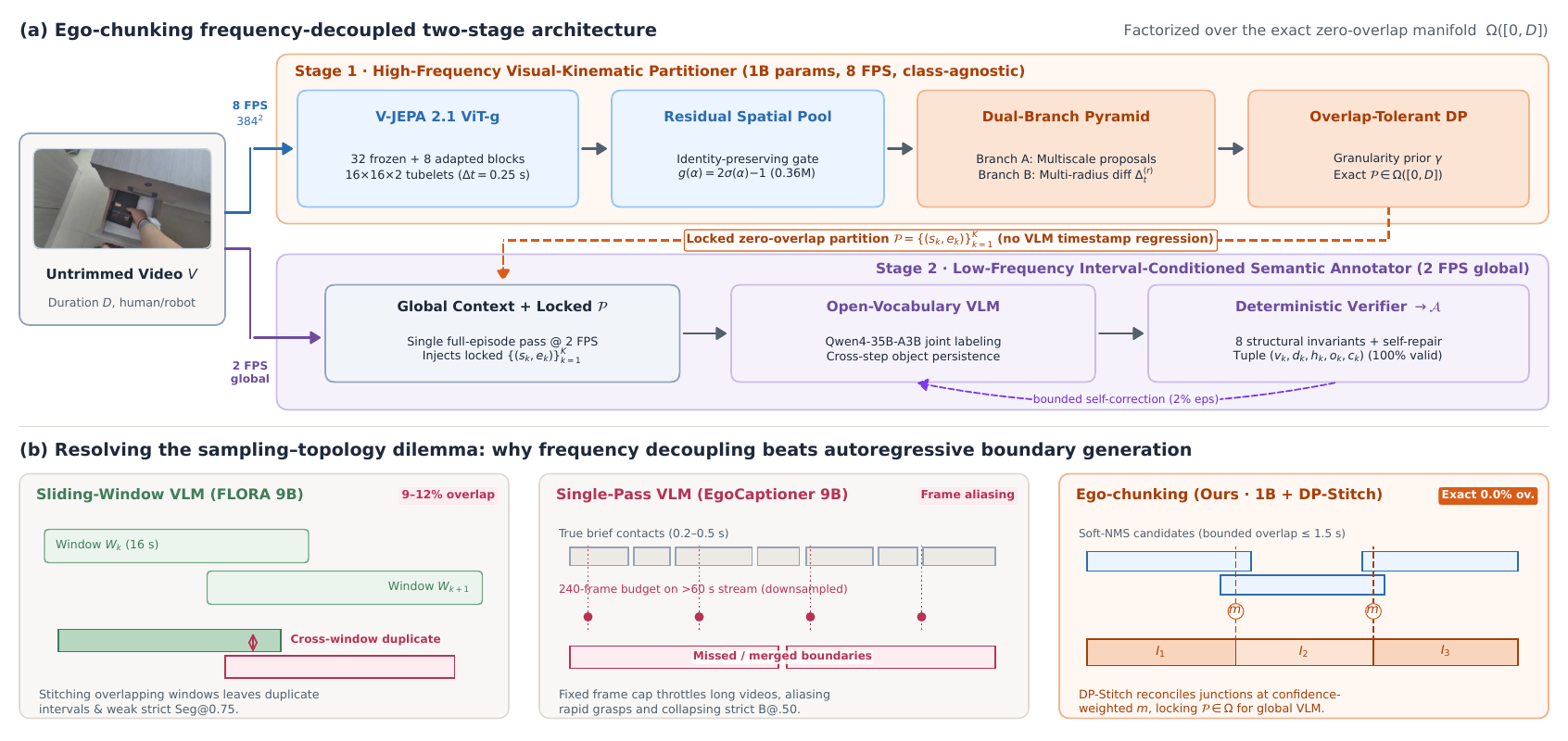}
    \vspace{-6pt}
    \caption{\textbf{Architecture and mechanism of Ego-chunking.} \textbf{(a)} Stage~1 encodes dense $8$\,FPS video through selectively adapted upper blocks of V-JEPA~2.1 ViT-g, identity-preserving spatial attention pooling, a dual-branch temporal pyramid, and overlap-tolerant DP-Stitch to emit an exact disjoint partition $\mathcal{P}\in\Omega([0,D])$. Stage~2 labels all $K$ locked intervals jointly from $2$\,FPS global context with deterministic structural verification. \textbf{(b)} Resolving the sampling--topology dilemma: sliding-window VLMs incur cross-window duplicates ($9$--$12\%$ overlap), single-pass VLMs suffer frame-budget aliasing on long streams, whereas Ego-chunking reconciles bounded-overlap candidates at confidence-weighted midpoints $m$ with $0.0\%$ overlap.}
    \label{fig:arch}
    \vspace{-6pt}
\end{figure*}

We now detail the frequency-decoupled architecture of Ego-chunking (Figure~\ref{fig:arch}). Stage~1 recovers an exact zero-overlap partition at high temporal frequency, and Stage~2 attaches structured open-vocabulary semantics over the locked intervals.

\subsection{Problem Formulation and Factorization}
\label{sec:formulation}

Given an untrimmed egocentric manipulation video $V$ of duration $D$\,s, our goal is to produce $K$ structured atomic action annotations $\mathcal{A} = \{(s_k, e_k, \mathbf{y}_k)\}_{k=1}^{K}$. Each semantic tuple $\mathbf{y}_k = (v_k, d_k, h_k, o_k, c_k)$ specifies a canonical base verb $v_k$, an atomic English description $d_k$, the interacting hand $h_k \in \{\text{left}, \text{right}, \text{both}, \text{none}\}$, the manipulated object class $o_k$, and a confidence score $c_k \in [0, 1]$. Unlike overlapping detection proposals, the intervals $\mathcal{P} = \{(s_k, e_k)\}_{k=1}^{K}$ must lie on the \emph{valid zero-overlap partition manifold}:
\begin{equation}
    \Omega([0, D]) = \bigl\{\mathcal{P} : 0 \le s_1 < e_1 \le \dots < e_K \le D\bigr\},
    \label{eq:manifold}
\end{equation}
ensuring $\operatorname{Ov}(\mathcal{P}) = 0$ while trimming idle lead and tail frames via $[s_1, e_K] \subseteq [0, D]$. Following our frequency-decoupling principle (Figure~\ref{fig:arch}), Ego-chunking factorizes the joint distribution over $\mathcal{Y} = \{\mathbf{y}_k\}_{k=1}^K$ as
\begin{equation}
    p(\mathcal{A} \mid V) = p_{\theta}\!\bigl(\mathcal{P} \mid \mathcal{S}_{\text{high}}(V)\bigr)\cdot p_{\phi}\!\bigl(\mathcal{Y} \mid \mathcal{S}_{\text{low}}(V),\, \mathcal{P}\bigr),
    \label{eq:factorization}
\end{equation}
where $\mathcal{S}_{\text{high}}(V)$ extracts a dense kinematic stream ($8$\,FPS, $384{\times}384$) and $\mathcal{S}_{\text{low}}(V)$ provides sparse global episode context ($2$\,FPS).

\subsection{High-Frequency Visual-Kinematic Partitioner}
\label{sec:stage1}

\textbf{Unified temporal grid and sub-step parameterization.} Hand-object contacts often last $0.1$--$0.3$\,s and occur near frame edges. We therefore decode full uncropped frames at $f_s = 8$\,FPS ($384{\times}384$). Non-overlapping 64-frame ($8.0$\,s) clips pass through V-JEPA~2.1 ViT-g \citep{vjepa21_2026} (40 blocks, $C=1408$, $16{\times}16{\times}2$ tubelets) to form $T = \lfloor D / \Delta t \rfloor$ tokens at $\Delta t = 0.25$\,s. Every continuous timestamp $b \in [0, D]$ maps to index $i = \mathrm{clip}(\mathrm{round}(b/\Delta t - 0.5), 0, T{-}1)$ and sub-step offset $\delta = \mathrm{clip}(b/\Delta t - (i{+}0.5), -0.5, 0.5)$, enabling exact timestamp recovery $\hat{b} = \mathrm{clip}((i + 0.5 + \delta)\Delta t, 0, D)$.

\textbf{Selective upper-layer adaptation and spatial pooling.} Freezing all 40 encoder blocks limits sensitivity to fine fingertip contacts, whereas full fine-tuning over long episodes is memory-intensive and risks overfitting to training tasks. Uniform spatial mean pooling over the $S = 24{\times}24 = 576$ spatial tokens $\mathbf{Z}_t \in \mathbb{R}^{S \times C}$ likewise dilutes localized hand motion with static background. We keep the patch embedder and lower 32 blocks frozen to retain general motion priors, and selectively adapt the upper 8 blocks (202.0M parameters) jointly with an \emph{identity-preserving residual spatial attention pooling} gate (0.36M parameters):
\begin{align}
    \mathbf{a}_t &= \sum_{s=1}^{S} \operatorname{softmax}_s\!\Bigl(\mathbf{w}_2^\top \mathrm{GELU}\bigl(\mathbf{W}_1 \mathrm{LN}(\mathbf{z}_{t,s})\bigr)\Bigr)\,\mathbf{z}_{t,s}, \\
    \mathbf{f}_t &= \bar{\mathbf{z}}_t + g(\alpha)\,(\mathbf{a}_t - \bar{\mathbf{z}}_t), \qquad g(\alpha) = 2\sigma(\alpha) - 1,
    \label{eq:spool}
\end{align}
where $\bar{\mathbf{z}}_t = \frac{1}{S}\sum_{s=1}^S \mathbf{z}_{t,s}$ and $\alpha$ initializes to $0$. Because $g(0) = 0$, Eq.~\eqref{eq:spool} reduces identically to uniform mean pooling at step zero. This allows stable warm-starting from frozen-backbone heads while smoothly focusing attention onto active manipulation contacts (converging to $g(\alpha) = +0.0138$).

\begin{algorithm}[!tb]
\caption{Overlap-Tolerant Partition Decoding (DP-Stitch)}
\label{alg:dp_stitch}
\scriptsize
\begin{algorithmic}[1]
\STATE \textbf{Input:} Soft-NMS proposals $\{(s_i, e_i, c_i)\}_{i=1}^{N}$ ($c_i \ge c_{\min}$); granularity prior $\gamma$; optional Branch-B curves $(\mathbf{p}_{\text{cut}}, \boldsymbol{\delta}_{\text{cut}}, \mathbf{p}_{\text{start/end}})$.
\STATE Sort proposals by midpoint $\frac{1}{2}(s_i{+}e_i)$; set weights $w_i \leftarrow c_i - \gamma$.
\FOR{$i = 1$ \textbf{to} $N$}
    \STATE $\mathrm{dp}[i] \leftarrow w_i$,\; $\mathrm{prev}[i] \leftarrow -1$
    \FOR{$j = 1$ \textbf{to} $i-1$}
        \STATE \textbf{if} $\mathrm{dp}[j]\le 0$ \textbf{or} $s_i\le s_j{+}0.15$ \textbf{or} $e_i\le e_j{+}0.15$ \textbf{then continue}
        \STATE $\mathrm{ov} \leftarrow e_j - s_i$
        \IF{$\mathrm{ov} > 0$}
            \STATE \textbf{if} $\mathrm{ov} > 1.5$ \textbf{or} $\mathrm{ov} > 0.45\min(e_i{-}s_i, e_j{-}s_j)$ \textbf{or} $\mathrm{tIoU}_{ij} > 0.25$ \textbf{then continue}
            \STATE $\pi_{ji} \leftarrow 0.08\,\mathrm{ov}$
        \ELSE
            \STATE $\pi_{ji} \leftarrow 0.02\min(s_i - e_j, 2.0)$
        \ENDIF
        \STATE \textbf{if} $\mathrm{dp}[j] + w_i - \pi_{ji} > \mathrm{dp}[i]$ \textbf{then} $\mathrm{dp}[i] \leftarrow \mathrm{dp}[j]+w_i-\pi_{ji}$, $\mathrm{prev}[i]\leftarrow j$
    \ENDFOR
\ENDFOR
\STATE Backtrack chain $\{(s'_k, e'_k, c'_k)\}_{k=1}^K$ from $\arg\max_i \mathrm{dp}[i]$.
\FOR{$k = 2$ \textbf{to} $K$}
    \IF{$s'_k < e'_{k-1}$ \textbf{or} $0 < s'_k - e'_{k-1} \le 1.0$}
        \STATE $m \leftarrow \mathrm{clip}\!\bigl((e'_{k-1}c'_{k-1}+s'_k c'_k)/(c'_{k-1}+c'_k),\; s'_{k-1}{+}0.15,\; e'_k{-}0.15\bigr)$
        \STATE $e'_{k-1} \leftarrow m,\; s'_k \leftarrow m$ \hfill \COMMENT{Exact $0.00\%$ overlap}
    \ENDIF
\ENDFOR
\STATE \textbf{if} Branch-B curves provided \textbf{then} refine junctions $m$ and endpoints $(s'_1, e'_K)$ to peak $(\mathbf{p}, \boldsymbol{\delta})$ within $\pm 0.75$\,s (Hybrid-DP).
\STATE \textbf{Return} strictly non-overlapping partition $\mathcal{P} = \{(s'_k, e'_k)\}_{k=1}^K \in \Omega([0, D])$.
\end{algorithmic}
\end{algorithm}

\textbf{Dual-branch temporal partitioning network.} Reliable partitioning requires both holistic interval grouping across $1$--$30$\,s spans and sharp local change-point detection. Over $\mathbf{F} \in \mathbb{R}^{C \times T}$, HybridSlicingNet (38.2M parameters, $D_h = 512$, 8 heads) builds a shared 6-level masked temporal Transformer pyramid $\{\mathbf{P}_\ell\}_{\ell=0}^{5}$ (strides $s_\ell \in \{1, 2, 4, 8, 16, 32\}$) feeding two complementary branches:
\begin{itemize}\setlength{\itemsep}{1.5pt}\setlength{\topsep}{1.5pt}
    \item \textbf{Branch A (multiscale proposal head).} Shared towers across all six levels predict actionness scores $\hat{y}_{\ell,i}$ and positive distances $(\hat{d}^l_{\ell,i}, \hat{d}^r_{\ell,i}) = \mathrm{ReLU}(\mathbf{r}_{\ell,i}\cdot \kappa_\ell)$, decoding candidate spans $[(i{+}0.5 - \hat{d}^l_{\ell,i})s_\ell\Delta t,\,(i{+}0.5 + \hat{d}^r_{\ell,i})s_\ell\Delta t]$. The branch minimizes Sigmoid Focal \citep{lin2017focal} and 1D Distance-IoU \citep{zheng2020diou} losses: $\mathcal{L}_{\text{prop}} = \mathcal{L}_{\text{focal}} + \mathcal{L}_{\text{DIoU}}$.
    \item \textbf{Branch B (temporal-difference boundary head).} A top-down feature pyramid restores native resolution ($\Delta t = 0.25$\,s). An explicit multi-radius difference operator then measures kinematic transitions across radii $r \in \{1, 2, 4, 8, 12\}$ ($0.25$--$3.0$\,s) over replicate-padded projections $\mathbf{u}_t \in \mathbb{R}^{D_h/4}$ with $\mathbf{d}_t^{(r)} = \mathbf{u}_{t+r} - \mathbf{u}_{t-r}$:
    \begin{equation}
        \Delta_t^{(r)} = \bigl[\mathbf{d}_t^{(r)},\; |\mathbf{d}_t^{(r)}|,\; 1 - \hat{\mathbf{u}}_{t-r}^\top\hat{\mathbf{u}}_{t+r}\bigr].
        \label{eq:diff}
    \end{equation}
    Dedicated heads predict active-span probabilities $\hat{\mathbf{p}}_{\text{act}}$ (BCE + Dice, $\mathcal{L}_{\text{act}}$), cutpoint and endpoint heatmaps $(\hat{\mathbf{p}}_{\text{cut}}, \hat{\mathbf{p}}_{\text{start}}, \hat{\mathbf{p}}_{\text{end}})$ via 1D Gaussian Focal Loss \citep{law2018cornernet}, sub-step offsets $\hat{\boldsymbol{\delta}} \in [-0.5, 0.5]^3$ via Smooth-$L_1$ ($\beta = 0.1$), and 128-D embeddings $\mathbf{e}_t$ regularized by a local boundary-aware contrastive loss $\mathcal{L}_{\text{con}}$ that pulls intra-segment pairs together and pushes cross-boundary pairs apart.
\end{itemize}

\textbf{Training objective and curriculum.} Both branches train jointly under $\mathcal{L} = \mathcal{L}_{\text{prop}} + 0.5\,\mathcal{L}_{\text{bd}}$, where $\mathcal{L}_{\text{bd}} = \mathcal{L}_{\text{cut}} + 0.5\mathcal{L}_{\text{act}} + 0.3(\mathcal{L}_{\text{start}} + \mathcal{L}_{\text{end}}) + \mathcal{L}_{\text{cut\_off}} + 0.5\mathcal{L}_{\text{span\_off}} + 0.2\mathcal{L}_{\text{con}}$. We use a two-stage data curriculum: broad adaptation on all training episodes (with $1.5\times$ oversampling of dense sequences containing $\ge 12$ actions), followed by boundary refinement on the human-verified subset $\mathcal{D}_{\text{ver}}$ with differential learning rates across backbone ($2{\times}10^{-5}$), temporal head ($5{\times}10^{-5}$), and pooling gate ($1{\times}10^{-4}$). Full optimization settings appear in Appendix~\ref{app:hparams}.

\subsection{Exact Zero-Overlap Decoding and Fusion}
\label{sec:decoding}

\textbf{Overlap-tolerant dynamic programming.} Consecutive actions naturally yield proposals overlapping by $0.2$--$1.2$\,s. Soft-NMS retains these overlaps ($\mathcal{P}\notin\Omega$), whereas strict disjoint dynamic programming ($e_j \le s_i + 0.05$\,s) discards valid neighboring proposals ($-6.03$ points AvgF1; Table~\ref{tab:ablations}). Our \textbf{Overlap-Tolerant Dynamic Programming} (DP-Stitch; Algorithm~\ref{alg:dp_stitch}) solves a maximum-weight chain with weights $w_i = c_i - \gamma$, permitting bounded overlap ($\mathrm{ov} \le 1.5$\,s, $\mathrm{tIoU} \le 0.25$) under penalty $0.08\,\mathrm{ov}$, and reconciles adjacent junctions at confidence-weighted midpoints. This guarantees $\mathcal{P} \in \Omega([0, D])$ with negligible latency and exposes a single scalar granularity prior $\gamma$ for zero-retraining density control.

\textbf{Boundary refinement and multi-representation fusion.} Optionally, Hybrid-DP snaps each junction and outer endpoint to Branch-B peaks within $\pm 0.75$\,s. To combine adapted fingertip sharpness with frozen cross-embodiment invariance, \textbf{Ego-chunking-Ens} fuses the adapted head and three frozen-backbone heads via 1D Weighted Boxes Fusion \citep[WBF-1D;][]{solovyev2021wbf} before Hybrid-DP with minimal latency overhead.

\begin{table*}[t]
\centering
\caption{\textbf{Gold-49k partitioning results.} \textsc{Test-Seen} (1,500 episodes) and \textsc{Test-Unseen} (2,004 episodes across 588 strictly unseen tasks). All decoding hyperparameters are selected on \textsc{Val-Seen}. Orange identifies our adapted models; shaded cells mark the best score per column. Throughput is measured per RTX PRO 5000 GPU.}
\label{tab:gold49k}
\vspace{2pt}
\footnotesize
\renewcommand{\arraystretch}{0.88}
\setlength{\tabcolsep}{3.2pt}
\resizebox{\textwidth}{!}{%
\begin{tabular}{@{}llcccccccccccc@{}}
\toprule
\multirow{2}{*}{\textbf{Model / system}} & \multirow{2}{*}{\textbf{Decoder}} & \multicolumn{4}{c}{\textbf{\textsc{Test-Seen} (1,500 eps)}} & \multicolumn{6}{c}{\textbf{\textsc{Test-Unseen} (2,004 eps / 588 unseen tasks)}} & \textbf{Ov.$\downarrow$} & \textbf{Speed$\uparrow$} \\
\cmidrule(lr){3-6}\cmidrule(lr){7-12}
 & & B@.25$\uparrow$ & B@.50$\uparrow$ & Seg75$\uparrow$ & \textbf{AvgF1$\uparrow$} & B@.25$\uparrow$ & B@.50$\uparrow$ & Seg50$\uparrow$ & Seg75$\uparrow$ & \textbf{AvgF1$\uparrow$} & Tail$\downarrow$ & (\%) & ($\times$RT) \\
\midrule
\tabgroup{14}{Autoregressive 9B baseline (zero-shot on Gold-49k)}
Flora-TempSeg (9B) & Raw (native) & 19.52 & 34.44 & 30.18 & 33.39 & 20.42 & 35.09 & 62.21 & 29.64 & 32.99 & 2.67s & 10.64 & 3.95$\times$ \\
Flora-TempSeg (9B) & Zero-Ov proj. & 19.64 & 36.07 & 26.08 & 30.27 & 21.02 & 37.11 & 60.53 & 26.38 & 30.58 & 2.56s & 0.00 & 3.95$\times$ \\
\tabgroup{14}{Frozen V-JEPA~2.1 ViT-g backbone (8\,FPS, $384{\times}384$) + class-agnostic temporal heads}
BoundaryDPNet ($\mathcal{D}_{\text{ver}}$) & Peak & 53.90 & 74.97 & 74.04 & 68.77 & 54.90 & 76.12 & 89.63 & 75.04 & 69.52 & \rankfirst{0.27s} & 0.00 & $\sim$9.5$\times$ \\
HybridSlicingNet (boundary only) & Viterbi DP & 57.47 & 76.69 & 72.11 & 67.34 & \rankfirst{59.38} & 78.01 & 86.22 & 71.86 & 67.50 & \rankfirst{0.27s} & 0.00 & $\sim$9.5$\times$ \\
ActionFormer-1C & DP-Stitch & 56.20 & 77.02 & 77.61 & 71.88 & 58.19 & 78.51 & 91.10 & 78.51 & 72.72 & 0.39s & 0.00 & $\sim$9.5$\times$ \\
Ego-chunking-Frozen (Hybrid, 2-stage) & DP-Stitch & 56.79 & 76.77 & 78.35 & 72.34 & 57.36 & 78.02 & 90.60 & 78.66 & 72.61 & 0.67s & 0.00 & $\sim$9.5$\times$ \\
Ego-chunking-Frozen-Ens (3 heads) & WBF-Hybrid & 56.81 & 76.97 & 77.78 & 72.07 & 58.55 & 78.40 & 91.13 & 78.45 & 72.82 & 0.32s & 0.00 & $\sim$9.4$\times$ \\
\midrule
\tabgroup{14}{Ours: selectively adapted top-8 V-JEPA~2.1 ViT-g + residual spatial attention pooling}
\textbf{Ego-chunking (Single, 1B)} & DP-Stitch & \ourscore{57.23} & \ourscore{77.26} & \ourbest{78.87} & \ourbest{72.82} & \ourscore{58.12} & \ourscore{78.10} & \ourscore{90.55} & \ourscore{78.27} & \ourscore{72.60} & \ourscore{0.58s} & \ourbest{0.00} & \ourbest{$\sim$9.5$\times$} \\
\textbf{Ego-chunking-Ens (Adapted + Frozen)} & WBF-Hybrid & \ourbest{57.34} & \ourbest{77.51} & \ourscore{78.09} & \ourscore{72.37} & \ourscore{58.65} & \ourbest{78.71} & \ourbest{91.24} & \ourbest{78.71} & \ourbest{73.02} & \ourscore{0.30s} & \ourbest{0.00} & \ourscore{$\sim$9.4$\times$} \\
\midrule
\multicolumn{2}{@{}l}{\textit{Best Ego-chunking vs.\ FLORA (raw / 0\% ov.)}} & \textit{+37.8} & \textit{+43.1} & \textit{+48.7} & \textit{+39.4} & \textit{+38.2} & \textit{+43.6} & \textit{+29.0} & \textit{+49.1} & \textit{+40.0/+42.4} & \textit{8.9$\times$$\downarrow$} & \textit{-10.6} & \textit{2.4$\times$$\uparrow$} \\
\bottomrule
\end{tabular}%
}
\vspace{-6pt}
\end{table*}

\subsection{Interval-Conditioned Semantic Annotation}
\label{sec:stage2}

Captioning isolated clips breaks object persistence, while asking a language model to regress timestamps causes boundary drift. Given the locked Stage-1 partition $\mathcal{P} = \{(s_k, e_k)\}_{k=1}^K$, Stage~2 encodes the full episode once at $2$\,FPS with native temporal frame markers and prompts an open-vocabulary vision-language model (Qwen4-35B-A3B; \citealp{qwen2026qwen4}) to label all $K$ intervals jointly. Deterministic verification checks segment count $K$, locked timestamp alignment, and action-tuple schema $(v_k, d_k, h_k, o_k, c_k)$ with bounded corrective feedback (Appendix~\ref{app:prompt}), achieving $100\%$ compliance across all benchmarks.

\section{Experiments}
\label{sec:experiments}

We evaluate Ego-chunking on in-domain and unseen-task partitioning, zero-shot multi-scene annotation, and cross-embodiment robotics transfer. All evaluations use fixed checkpoints and report complete system comparisons alongside controlled ablations.

\subsection{Benchmarks, Baselines, and Protocol}
\label{sec:setup}

\textbf{Gold-49k.} We train and evaluate in-domain partitioning on Gold-49k (49,253 demonstrations across 19 sources and 9,793 tasks). Filtering 159 episodes with unrefined labels, $>100$\,ms overlaps, or truncated streams yields 49,094 clean episodes ($686.5$\,h; mean $50.65$\,s, $7.68$ segments/episode, $6.24$\,s/segment), split disjointly into Train (42,590; 36,706 human-verified $\mathcal{D}_{\text{ver}}$), \textsc{Val-Seen} (1,500), \textsc{Val-Unseen} (1,500; 492 unseen tasks), \textsc{Test-Seen} (1,500), and \textsc{Test-Unseen} (2,004 episodes, 588 strictly unseen tasks). Decoding hyperparameters are selected solely on \textsc{Val-Seen}.

\textbf{Zero-shot external benchmarks.} We test strictly zero-shot transfer across three external suites:
\begin{table*}[t]
\centering
\caption{\textbf{Zero-shot dense-action transfer on Ego-100C} (100 episodes, 1,387 segments; 13.87 vs.\ 7.68 segments/episode in Gold-49k). Proprietary VLM API references report Micro composite scores ($S_{\text{comp}} = 0.50\,\text{Cut}@0.3\text{s} + 0.25\,\text{End}@0.3\text{s} + 0.25\,\text{Seg}@0.50$). Adjusting $\gamma$ requires no retraining.}
\label{tab:100c}
\vspace{2pt}
\footnotesize
\renewcommand{\arraystretch}{0.86}
\setlength{\tabcolsep}{3.4pt}
\resizebox{\textwidth}{!}{%
\begin{tabular}{@{}llcccccccccc@{}}
\toprule
\textbf{Model / system} & \textbf{Setting / decoder} & \textbf{$S_{\text{comp}}$$\uparrow$} & \textbf{$S_{\text{comp}}$$\uparrow$} & \textbf{$S_{\text{std}}$$\uparrow$} & \textbf{Cut@.3s$\uparrow$} & \textbf{Seg50$\uparrow$} & \textbf{Seg75$\uparrow$} & \textbf{B@.50$\uparrow$} & \textbf{AvgF1$\uparrow$} & \textbf{Bias} & \textbf{Ov.$\downarrow$} \\
 & & \textbf{(Micro)} & \textbf{(Macro)} & (Micro) & (\%) & (\%) & (\%) & (\%) & (\%) & (segs) & (\%) \\
\midrule
\tabgroup{12}{Proprietary commercial VLM APIs (external reference; Micro only)}
ByteDance / Tencent / Qwen APIs & Closed-source API & 69.18 / 62.89 / 57.72 & --- & --- & --- & --- & --- & --- & --- & --- & --- \\
\tabgroup{12}{Open-weight models (strictly zero-shot, pure video without task priors)}
Flora-TempSeg (9B) & Native raw & 44.45 & 39.54 & 42.25 & 46.30 & 60.56 & 31.21 & 53.17 & 34.09 & \rankfirst{-1.85} & 11.95 \\
Flora-TempSeg (9B) & Zero-Ov proj. & 44.54 & 39.13 & 42.33 & 47.48 & 59.30 & 30.09 & 56.08 & 32.63 & -2.95 & 0.00 \\
Ego-chunking-Frozen-Ens (3 heads) & WBF-DP ($\gamma{=}0.12$) & \rankfirst{53.62} & 56.82 & \rankfirst{51.40} & \rankfirst{53.33} & \rankfirst{70.71} & 46.95 & \rankfirst{66.20} & \rankfirst{46.43} & -3.50 & 0.00 \\
Ego-chunking (Single, 1B) & DP-Stitch ($\gamma{=}0.40$) & 44.07 & 56.90 & 41.88 & 41.05 & 61.98 & 45.23 & 58.15 & 42.77 & -6.25 & 0.00 \\
\textbf{Ego-chunking (Single, 1B)} & DP-Stitch ($\gamma{=}0.25$) & \ourscore{49.65} & \ourscore{60.49} & \ourscore{47.47} & \ourscore{48.71} & \ourscore{67.55} & \ourscore{44.69} & \ourscore{63.41} & \ourscore{43.95} & \ourscore{-4.47} & \ourbest{0.00} \\
\textbf{Ego-chunking (Single, 1B)} & DP-Stitch ($\gamma{=}0.12$) & \ourscore{50.36} & \ourscore{59.44} & \ourscore{48.25} & \ourscore{49.75} & \ourscore{68.07} & \ourscore{44.72} & \ourscore{64.23} & \ourscore{44.03} & \ourscore{-3.59} & \ourbest{0.00} \\
\textbf{Ego-chunking-Ens (Adapted + Frozen)} & WBF-Hyb ($\gamma{=}0.25$) & \ourscore{51.80} & \ourbest{60.54} & \ourscore{49.56} & \ourscore{51.24} & \ourscore{69.31} & \ourbest{47.20} & \ourscore{63.86} & \ourscore{46.19} & \ourscore{-4.31} & \ourbest{0.00} \\
\textbf{Ego-chunking-Ens (Adapted + Frozen)} & WBF-Hyb ($\gamma{=}0.12$) & \ourscore{52.39} & \ourscore{60.43} & \ourscore{50.22} & \ourscore{52.41} & \ourscore{69.23} & \ourscore{47.09} & \ourscore{64.93} & \ourscore{45.95} & \ourscore{-3.53} & \ourbest{0.00} \\
\bottomrule
\end{tabular}%
}
\vspace{-6pt}
\end{table*}

\begin{table*}[t]
\centering
\caption{\textbf{Full two-stage zero-shot evaluation on Ego-100A} (100 episodes, 8 scenes, 1,357 ground-truth segments). Zero-prior \textbf{Ego-chunking} (1B partitioner, $\gamma{=}0.25$ + Qwen4-35B-A3B) vs.\ official two-stage \textbf{FLORA} (9B+27B with task-name priors) and single-pass \textbf{EgoCaptioner} (9B, zero-prior). Semantics are evaluated on 1-to-1 matched segments ($\text{tIoU}\ge 0.50$).}
\label{tab:100a}
\vspace{2pt}
\footnotesize
\renewcommand{\arraystretch}{0.86}
\setlength{\tabcolsep}{4.0pt}
\resizebox{\textwidth}{!}{%
\begin{tabular}{@{}lcccc@{}}
\toprule
\textbf{Evaluation metric (Ego-100A, 100 episodes / 1,357 GT segs)} & \textbf{Ego-chunking (Ours, 994)} & \textbf{FLORA Raw (1,214)} & \textbf{FLORA 0\% Ov.\ (1,108)} & \textbf{EgoCaptioner (9B, 1,664)} \\
\midrule
\tabgroup{5}{Temporal partitioning and topological integrity}
Composite Score $S_{\text{comp}}$ (Micro / Macro)$\uparrow$ & \ourbest{52.74 / 59.01} & 41.99 / 33.81 & 41.97 / 33.32 & 25.30 / 26.68 \\
Standard Score $S_{\text{std}}$ (Micro / Macro)$\uparrow$ & \ourbest{50.46 / 51.60} & 40.39 / 30.38 & 40.37 / 29.94 & 24.51 / 25.10 \\
\textbf{Avg Segment F1 (0.50:0.05:0.95)}$\uparrow$ & \ourbest{47.81} & 33.17 & 30.46 & 17.19 \\
Segment F1 @0.50 / @0.75 / @0.90$\uparrow$ & \ourbest{71.63 / 48.15 / 23.22} & 58.65 / 31.19 / 12.14 & 57.69 / 27.18 / 10.39 & 39.99 / 13.97 / 3.11 \\
Internal Boundary F1 @$\pm$0.25s / $\pm$0.50s / $\pm$1.00s$\uparrow$ & \ourbest{46.69 / 66.61 / 75.83} & 40.67 / 50.78 / 61.34 & 42.69 / 54.04 / 65.21 & 20.61 / 36.65 / 50.32 \\
Active-Span IoU$\uparrow$ / Lead MAE$\downarrow$ / Tail MAE$\downarrow$ & \ourbest{94.99\%} / 0.42s / \ourbest{1.98s} & 88.15\% / \rankfirst{0.00s} / 4.07s & 88.16\% / \rankfirst{0.00s} / 4.12s & 87.66\% / 0.24s / 3.79s \\
\textbf{Temporal Overlap Rate (Eps w/ Ov.$>$0)}$\downarrow$ & \ourbest{0.00\% (0/100)} & 11.31\% (70/100) & 0.00\% (projected) & \rankfirst{0.00\% (0/100)} \\
Per-Ep Win / Tie / Loss (Ego-chunking AvgF1, margin $>0.5$) & --- & \ourbest{83 / 1 / 16 (5.2$\times$)} & \ourbest{85 / 1 / 14 (6.1$\times$)} & \ourbest{90 / 1 / 9 (10.0$\times$)} \\
\midrule
\tabgroup{5}{Structured schema compliance and matched-segment semantic alignment ($\text{tIoU} \ge 0.50$)}
Schema Validity / Verb (Exact/Syn.) / Object Overlap & \ourbest{100/100 / 50.8/56.4\% / 63.8\%} & N/A (phrase only) & N/A & N/A (narrative prose) \\
\textbf{Interacting Hand Accuracy (GT-Labeled / All)}$\uparrow$ & \ourbest{77.51\% / 78.62\%} & 54.18\% / 52.32\% & 54.18\% / 52.32\% & 52.71\% / 55.50\% \\
Lexical Caption Token-F1 vs.\ GT$^\dagger$ & 41.91\% (zero-prior, 12.1w) & \rankfirst{62.09\%} (prior, 7.7w) & 62.09\% & 16.32\% (41.4w prose) \\
\bottomrule
\multicolumn{5}{@{}p{0.99\textwidth}@{}}{\scriptsize $^\dagger$GT captions (7.6w) and task-prior FLORA (7.7w) use terse clauses; zero-prior Ego-chunking outputs complete sentences (12.1w), while EgoCaptioner targets rich narration (41.4w). Controlled rubric-based semantic evaluation is reported on WGO-Bench (Table~\ref{tab:wgo}).}
\end{tabular}%
}
\vspace{-6pt}
\end{table*}

(i) \textbf{Ego-100C} (100 episodes, 1,387 segments; $13.87$ per video, nearly $2\times$ denser than Gold-49k), compared against Flora-TempSeg and Micro reference scores from three commercial VLM APIs (ByteDance, Tencent, Qwen);
(ii) \textbf{Ego-100A} (100 episodes, 1,357 segments, 8 scenes), comparing zero-prior Ego-chunking against official two-stage FLORA (with task-name priors) and single-pass EgoCaptioner; and
(iii) public \textbf{WGO-Bench} \citep{macrodata2026wgo} (100 episodes, 743 segments, zero overlap), separating human \textbf{HomER} (25 episodes, 470 segments) from robotic \textbf{DROID} (50 episodes, 150 segments) and \textbf{Galaxea} (25 episodes, 123 segments). Ego-chunking trains on \emph{zero robot demonstrations}.

\textbf{Metrics and baseline reproduction.} Under 1-to-1 Hungarian matching \citep{kuhn1955hungarian}, we report Boundary F1 (B@.25/.50/1.0), Segment F1 (Seg50/75/90), \textbf{Avg Seg-F1} ($0.50{:}0.05{:}0.95$), Active-Span IoU, Lead/Tail MAE, Overlap rate, and matched ($\text{tIoU}\ge 0.50$) semantics, plus the composite score $S_{\text{comp}} = 0.50\,\text{Cut}@0.3\text{s} + 0.25\,\text{End}@0.3\text{s} + 0.25\,\text{Seg}@0.50$ and standard-denominator $S_{\text{std}}$ on Ego-100C/100A. On WGO-Bench, we follow the public protocol \citep{macrodata2026wgo,leng2026flora}: outer-edge snapping (reporting both snapped and raw), maximum-cardinality matching at $\text{tIoU}\ge 0.75$, equal-weight subset averaging, and the public text-only caption rubric. Official Flora-TempSeg (9B) runs in native precision with its 120\,s demo limit lifted (Appendices~\ref{app:hparams}--\ref{app:flora_cap}), and official EgoCaptioner (9B, 4\,FPS / 240-frame cap; \citealp{tang2026egocaptioner}) runs zero-shot on Ego-100A and WGO-Bench. Published WGO-Bench baselines---GPT-6 Astra \citep{openai2026gpt6astra}, GPT-5.6 Sol/Luna \citep{openai2026gpt56}, Gemini 3.8/3.5 Flash and 3.1 Pro \citep{google2026gemini38flash,google2026gemini35flash,google2026gemini31pro}, Claude Opus/Sonnet 5 \citep{anthropic2026claudeopus5,anthropic2026claudesonnet5}, Qwen3.5 \citep{qwen35_2026}, Kimi K3 \citep{kimiteam2026kimik3}, Refiner \citep{macrodata2026refiner}, LeRobot \citep{lerobot2026v060}, Pegasus 1.5 \citep{twelvelabs2026pegasus15}, and FLORA---are taken directly from \citet{leng2026flora}.

\subsection{In-Domain and Unseen-Task Partitioning (Gold-49k)}
\label{sec:res_gold}

\begin{figure*}[t]
    \centering
    \includegraphics[width=0.98\textwidth]{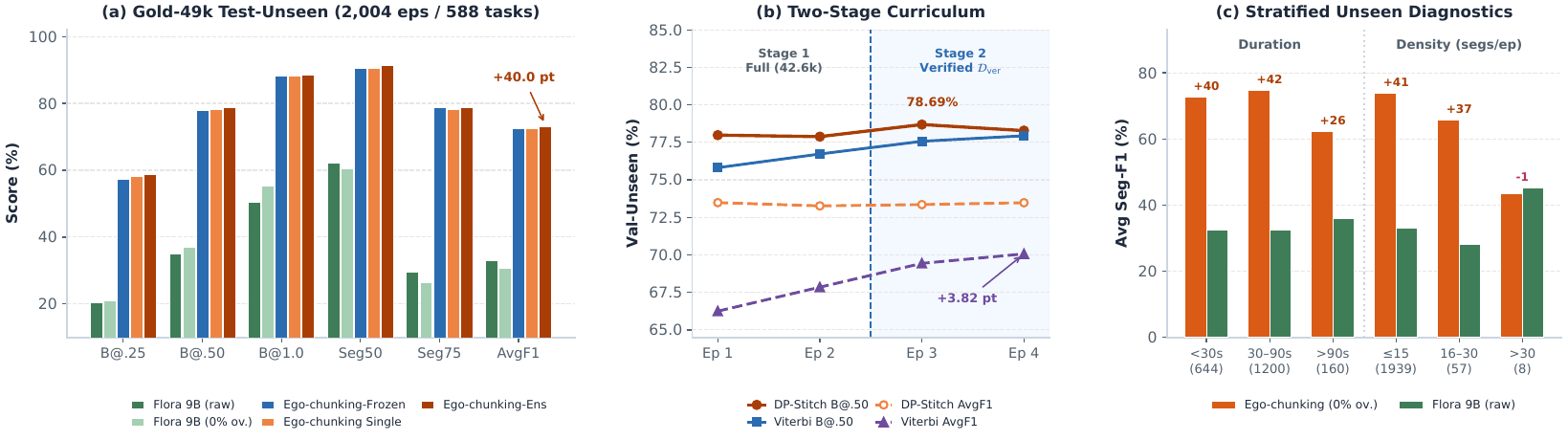}
    \vspace{-6pt}
    \caption{\textbf{Gold-49k partitioning and curriculum analysis.} \textbf{(a)} On \textsc{Test-Unseen} (2,004 episodes, 588 held-out tasks), Ego-chunking beats 9B Flora-TempSeg by $+39.6$--$42.4$ points in Avg Seg-F1 and $+48.6$ in Seg@0.75 at $0.0\%$ overlap. \textbf{(b)} Refining on human-verified $\mathcal{D}_{\text{ver}}$ (Epochs~3--4) lifts Viterbi unseen AvgF1 by $+3.82$ points and DP-Stitch B@.50 to $78.69\%$. \textbf{(c)} Stratified unseen Avg Seg-F1 across duration and density bins shows $+26$ to $+42$ point gains on $99.6\%$ of episodes, while exposing the rare $>30$-segment burst regime ($N{=}8$).}
    \label{fig:gold_epochs}
    \vspace{-6pt}
\end{figure*}

\begin{figure*}[t]
    \centering
    \includegraphics[width=0.98\textwidth]{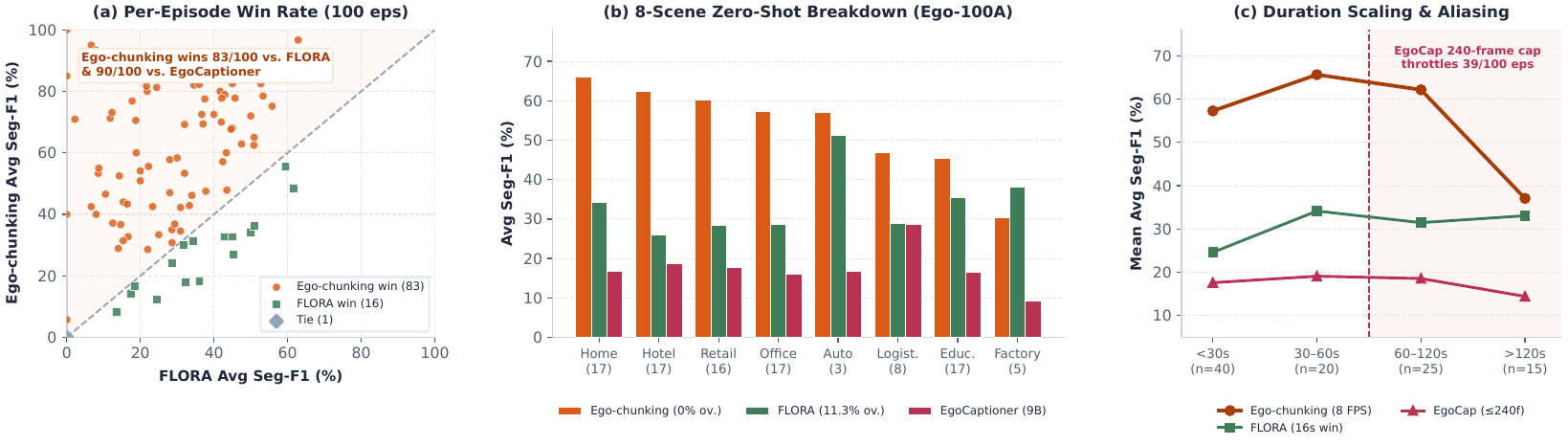}
    \vspace{-6pt}
    \caption{\textbf{Zero-shot multi-scene diagnostics on Ego-100A (100 episodes, 8 scenes).} \textbf{(a)} Per-episode Avg Seg-F1: Ego-chunking wins \textbf{83/100} vs.\ FLORA ($5.2\times$) and \textbf{90/100} vs.\ EgoCaptioner ($10.0\times$). \textbf{(b)} 8-scene three-way breakdown: Ego-chunking leads 7/8 scenes, outperforming FLORA by $+28$--$36$ points across home, hotel, retail, and office streams. \textbf{(c)} Duration scaling confirms that EgoCaptioner's 240-frame cap throttles $39/100$ episodes ($>60$\,s), whereas $8$\,FPS Ego-chunking stays sharp across long streams.}
    \label{fig:100a_analysis}
    \vspace{-6pt}
\end{figure*}

\begin{table*}[t]
\centering
\caption{\textbf{WGO-Bench results (100 episodes / 743 segments).} Subset scores and equal-weight averages (\%, $\uparrow$) under the public protocol \citep{macrodata2026wgo} (outer-edge snapping, 1-to-1 matching at $\text{tIoU}\ge 0.75$). Proprietary, open-weight, and published FLORA rows are from \citet{leng2026flora}; shaded cells mark the best score per column, and orange identifies Ego-chunking (\textbf{zero robot training data}, exact $0.0\%$ overlap). $^{\dagger}$Controlled evaluations share Qwen4-35B-A3B and the WGO text-only rubric (calibrated by FLORA+Qwen4: $34.3\%$ vs.\ published $34.5\%$). Pipeline comparisons appear in Table~\ref{tab:wgo_pipelines}.}
\label{tab:wgo}
\vspace{1pt}
\footnotesize
\renewcommand{\arraystretch}{0.80}
\setlength{\tabcolsep}{3.8pt}
\resizebox{\textwidth}{!}{%
\begin{tabular}{@{}lrrrrrrrrrrrrr@{}}
\toprule
& \multicolumn{4}{c}{\shortstack{\textbf{Segmentation}\\F1@0.75 $\uparrow$}} &
  \multicolumn{4}{c}{\shortstack{\textbf{Captioning}\\Gold-window acc.\ $\uparrow$}} &
  \multicolumn{4}{c}{\shortstack{\textbf{Joint annotation}\\Semantic F1@0.75 $\uparrow$}} &
  \shortstack{\textbf{Ov.}\\(\%) $\downarrow$} \\
\cmidrule(lr){2-5}\cmidrule(lr){6-9}\cmidrule(lr){10-13}\cmidrule(l){14-14}
\textbf{Model / system} & HomER & DROID & Galax. & \textbf{Avg} &
  HomER & DROID & Galax. & \textbf{Avg} &
  HomER & DROID & Galax. & \textbf{Avg} & \\
\midrule
\tabgroup{14}{Proprietary models (common pipeline; \citealp{leng2026flora})}
GPT-6 Astra        & 25.2 & \rankfirst{65.5} & 47.2 & 46.0 & \rankfirst{64.0} & \rankfirst{82.0} & \rankfirst{86.2} & \rankfirst{77.4} & 19.3 & \rankfirst{54.5} & 43.1 & \rankfirst{39.0} & --- \\
GPT-5.6 Sol        & 23.5 & 44.0 & 33.5 & 33.7 & 48.7 & 62.7 & 58.5 & 56.6 & 16.9 & 33.6 & 23.4 & 24.6 & --- \\
GPT-5.6 Luna       & 20.6 & 32.3 & 37.8 & 30.2 & 46.8 & 55.3 & 57.7 & 53.3 & 13.3 & 22.3 & 24.0 & 19.9 & --- \\
Gemini 3.8 Flash   & 23.9 & 30.8 & 24.5 & 26.4 & 63.0 & 70.0 & 79.7 & 70.9 & \rankfirst{20.6} & 23.7 & 20.9 & 21.7 & --- \\
Gemini 3.1 Pro     & 12.0 & 27.0 & 38.1 & 25.7 & 57.7 & 58.7 & 56.9 & 57.8 & 7.5  & 14.9 & 29.4 & 17.3 & --- \\
Claude Opus 5      & 10.6 & 38.8 & 27.2 & 25.5 & 45.1 & 50.0 & 52.8 & 49.3 & 7.4  & 20.1 & 18.7 & 15.4 & --- \\
Claude Sonnet 5    & 3.2  & 29.5 & 29.6 & 20.8 & 36.8 & 31.3 & 37.4 & 35.2 & 2.6  & 10.9 & 19.4 & 11.0 & --- \\
\tabgroup{14}{Open-weight general models (common pipeline; \citealp{leng2026flora})}
Qwen3.5-27B        & 12.7 & 28.8 & 25.7 & 22.4 & 42.3 & 39.3 & 49.6 & 43.7 & 5.4  & 15.8 & 20.0 & 13.7 & --- \\
Qwen3.5-397B-A17B  & 10.5 & 28.7 & 19.4 & 19.5 & 47.0 & 44.7 & 46.3 & 46.0 & 8.2  & 14.0 & 11.5 & 11.2 & --- \\
Kimi K3            & 18.9 & 28.2 & 31.1 & 26.1 & 44.0 & 57.3 & 50.4 & 50.6 & 12.7 & 17.9 & 19.6 & 16.7 & --- \\
\tabgroup{14}{Specialized robotics and egocentric annotation systems}
EgoCaptioner (9B)$^{\dagger}$        & 15.5 & 2.7  & 15.4 & 11.2 & ---  & ---  & ---  & ---  & 7.8  & 0.0  & 7.7  & 5.2  & 0.0 \\
FLORA (9B + 27B RL)                  & 23.9 & 56.1 & 70.8 & 50.3 & \rankfirst{64.0} & 55.3 & 74.8 & 64.7 & 17.9 & 32.5 & 53.1 & 34.5 & --- \\
FLORA-TempSeg (9B) + Qwen4$^{\dagger}$ & 24.7 & 54.2 & 68.7 & 49.2 & 52.6 & 62.7 & 74.8 & 63.3 & 14.0 & 32.5 & 56.4 & 34.3 & 9.4 \\
\midrule
\tabgroup{14}{Ours (zero robot training data; zero-shot Qwen4-35B-A3B Stage~2)}
\textbf{Ego-chunking (Single, 1B)} + Qwen4$^{\dagger}$ & \ourscore{31.5} & \ourscore{43.2} & \ourscore{79.0} & \ourscore{51.2} & \ourscore{52.6} & \ourscore{62.7} & \ourscore{74.8} & \ourscore{63.3} & \ourscore{17.1} & \ourscore{30.0} & \ourscore{62.2} & \ourscore{36.5} & \ourbest{0.0} \\
\textbf{Ego-chunking-Ens} + Qwen4$^{\dagger}$          & \ourbest{34.2}  & \ourscore{54.4} & \ourbest{82.9}  & \ourbest{57.2}  & \ourscore{52.6} & \ourscore{62.7} & \ourscore{74.8} & \ourscore{63.3} & \ourscore{14.1} & \ourscore{33.8} & \ourbest{64.2}  & \ourscore{37.4} & \ourbest{0.0} \\
\bottomrule
\end{tabular}%
}
\vspace{-8pt}
\end{table*}

\begin{figure*}[t]
    \centering
    \includegraphics[width=0.98\textwidth]{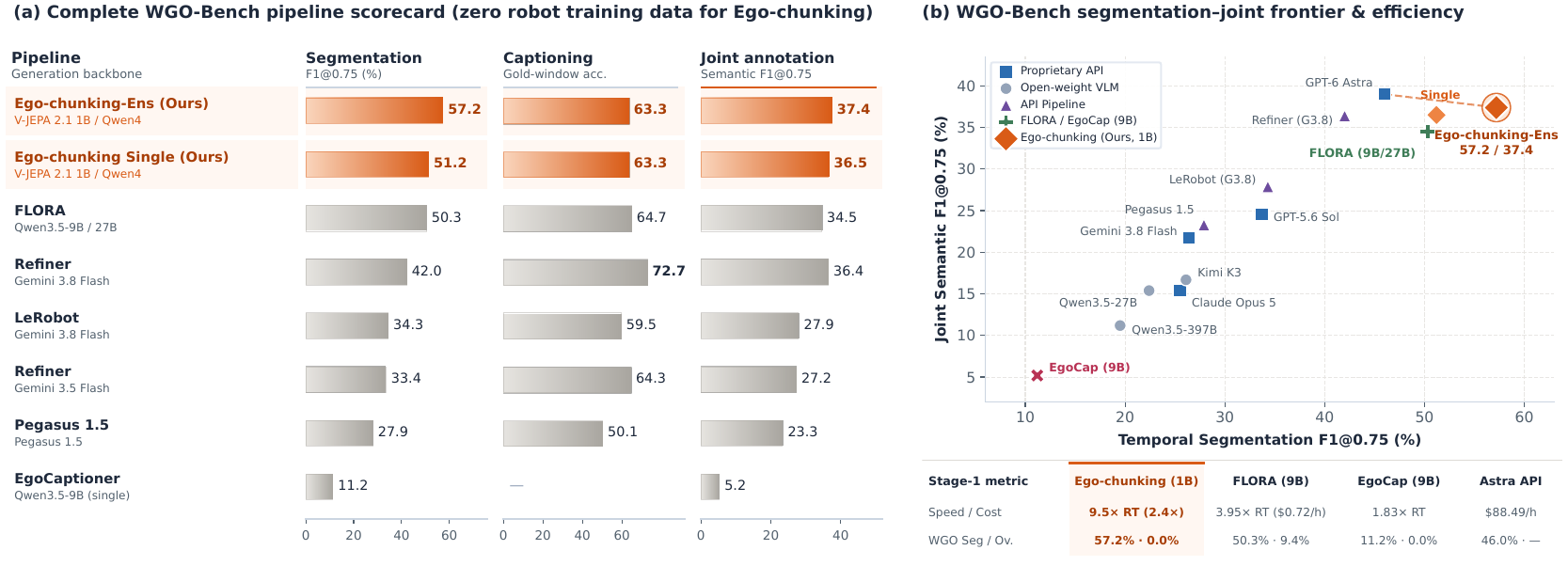}
    \vspace{-6pt}
    \caption{\textbf{WGO-Bench pipeline scorecard and quality--efficiency frontier.} \textbf{(a)} Across all evaluated annotation pipelines, zero-robot-data \textbf{Ego-chunking-Ens + Qwen4} ranks first in both temporal segmentation ($57.2\%$) and joint semantic F1 ($37.4\%$). \textbf{(b)} Segmentation vs.\ joint semantic frontier across 14 models and pipelines: compact 1B Ego-chunking achieves $2.4\times$ higher Stage-1 throughput than 9B FLORA ($5.2\times$ faster than EgoCaptioner) with exact $0.0\%$ overlap.}
    \label{fig:pipeline_frontier}
    \vspace{-6pt}
\end{figure*}

\begin{figure*}[t]
    \centering
    \includegraphics[width=0.98\textwidth]{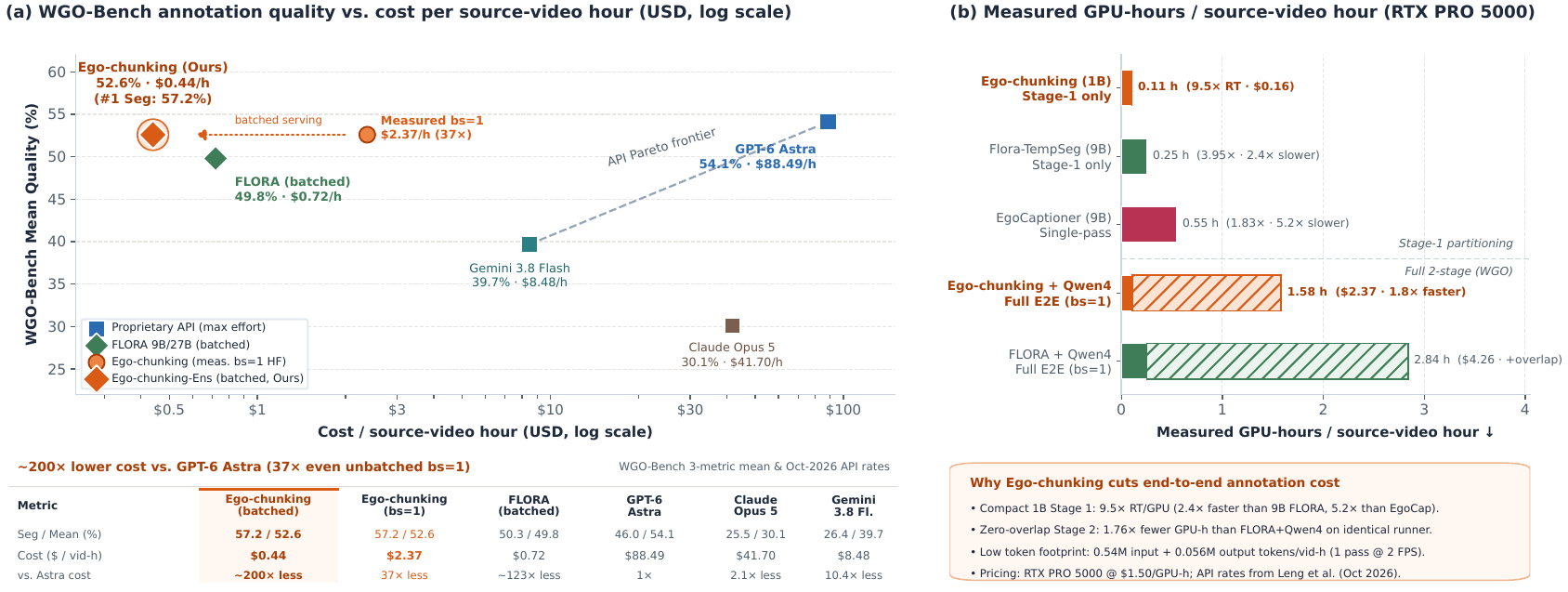}
    \vspace{-6pt}
    \caption{\textbf{Annotation quality versus cost per source-video hour and measured GPU footprint.} \textbf{(a)} WGO-Bench three-metric mean quality (equal average of Seg@0.75, gold-window caption accuracy, and Joint@0.75) vs.\ cost per source-video hour (USD, log scale; API rates and FLORA's batched 8$\times$GB300 estimate from \citealp{leng2026flora}). Even our unbatched \texttt{bs=1} HuggingFace deployment costs $\$2.37$/h ($37\times$ below GPT-6 Astra), dropping to $\$0.44$/h ($\sim 200\times$ below Astra) under batched Stage-2 serving. \textbf{(b)} Directly measured RTX PRO 5000 GPU-hours per source-video hour: Stage~1 is $2.4\times$ faster than 9B FLORA and $5.2\times$ faster than EgoCaptioner, while zero-overlap partitions cut Stage-2 runtime by $1.76\times$ on the identical runner. Full accounting appears in Appendix~\ref{app:hparams}.}
    \label{fig:cost}
    \vspace{-6pt}
\end{figure*}

\begin{figure*}[t]
    \centering
    \includegraphics[width=0.98\textwidth]{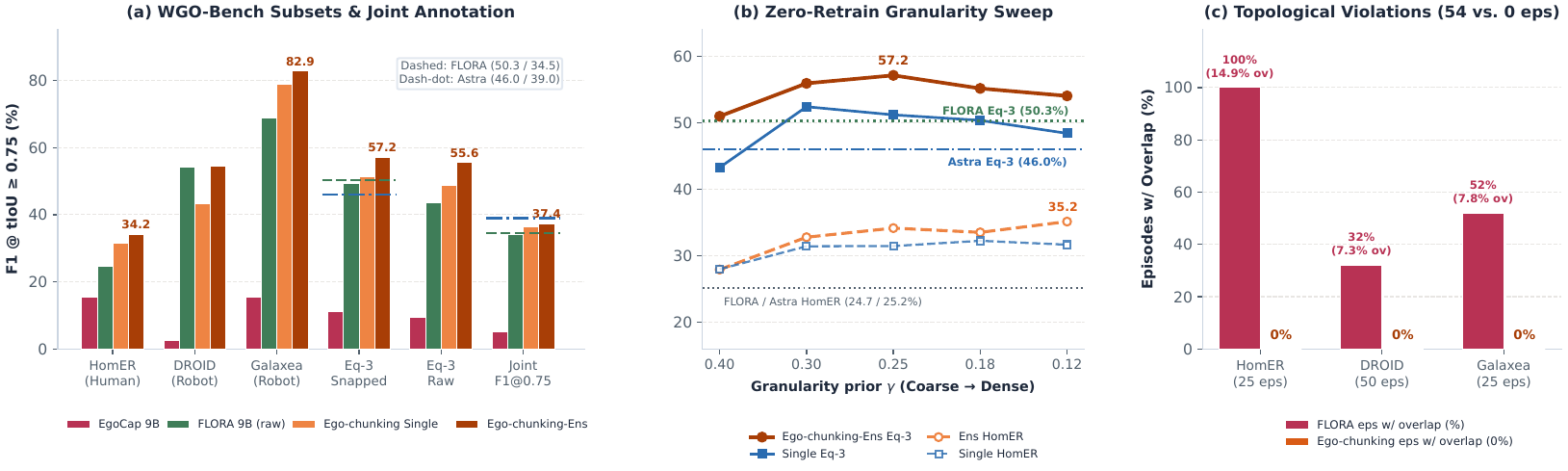}
    \vspace{-6pt}
    \caption{\textbf{Zero-shot WGO-Bench cross-embodiment analysis (100 episodes, zero robot training data).} \textbf{(a)} Subset Seg@0.75 (snapped and Raw Eq-3) and Track-3 Joint@0.75 vs.\ EgoCaptioner, FLORA, and GPT-6 Astra. \textbf{(b)} Across all five $\gamma\in[0.12,0.40]$, \textbf{Ego-chunking-Ens} strictly surpasses FLORA and GPT-6 Astra on both Eq-3 and human HomER without retraining. \textbf{(c)} Topological violations: FLORA produces overlapping intervals on \textbf{54/100} episodes (100\% of HomER, 52\% of Galaxea, 32\% of DROID) vs.\ \textbf{0/100} for Ego-chunking.}
    \label{fig:wgo}
    \vspace{-6pt}
\end{figure*}

Table~\ref{tab:gold49k} and Figure~\ref{fig:gold_epochs} report results across all 3,504 Gold-49k test episodes.

\textbf{Accuracy, topology, and speed.} On \textsc{Test-Unseen}, single-model \textbf{Ego-chunking (1B)} attains \textbf{72.60\% Avg Seg-F1}, \textbf{90.55\% Seg@0.50}, \textbf{78.27\% Seg@0.75}, and \textbf{78.10\% B@.50} at \textbf{0.00\% overlap}. This outperforms 9B Flora-TempSeg ($32.99\%$ raw; $30.58\%$ zero-overlap) by \textbf{+39.61 to +42.02 points}. The margin widens under strict localization: FLORA trails by 48.63 points on Seg@0.75 and 37.70 points on B@.25, showing that low-resolution autoregressive decoding cannot match high-frequency kinematic regression. Ego-chunking also reduces Tail MAE by $4.6\times$ ($0.58$\,s vs.\ $2.67$\,s) while running at \textbf{2.4$\times$ speed} ($\sim$9.5$\times$ vs.\ $3.95\times$ real-time/GPU) with $9\times$ fewer parameters.

\textbf{Branch complementarity and adaptation.} Among frozen-backbone heads, the boundary-only branch gives the sharpest raw cutpoints (B@.25 $59.38\%$, Tail MAE $0.27$\,s), while proposal-based DP-Stitch lifts holistic Avg Seg-F1 by $+5.1$ points ($67.50\% \to 72.61\%$). Selectively adapting the upper 8 blocks with residual spatial pooling raises \textsc{Test-Seen} Avg Seg-F1 to \textbf{72.82\%} ($+0.48$), unseen B@.25 by $+0.76$ ($57.36\% \to 58.12\%$), and Tail MAE ($0.67 \to 0.58$\,s). Fusing adapted and frozen heads in \textbf{Ego-chunking-Ens} achieves \textbf{73.02\%} unseen Avg Seg-F1 and $0.30$\,s Tail MAE ($8.9\times$ lower than FLORA).

\subsection{Zero-Shot Dense and Multi-Scene Transfer}
\label{sec:res_external}

\textbf{Dense-action shift on Ego-100C.} Under a nearly $2\times$ density shift (Table~\ref{tab:100c}), single-model Ego-chunking outperforms Flora-TempSeg by \textbf{+5.91 points Micro} ($50.36\%$ vs.\ $44.45\%$), \textbf{+20.95 points Macro} ($60.49\%$ vs.\ $39.54\%$), and \textbf{+13.51 points Seg@0.75}, with $0.00\%$ vs.\ $11.95\%$ overlap. Upper-layer adaptation contributes $+5.05$ points Macro over frozen features ($55.44\% \to 60.49\%$), while \textbf{Ego-chunking-Ens} reaches \textbf{60.54\% Macro} ($52.39\%$ Micro; frozen ensemble $53.62\%$ Micro). Compared with commercial VLM API references (Micro only: Qwen $57.72\%$, Tencent $62.89\%$, ByteDance $69.18\%$), compact open-weight Ego-chunking exceeds $60\%$ Macro on typical-density videos; Micro lags primarily on ultra-dense bursts (Section~\ref{sec:discussion}).

\textbf{Full two-stage annotation on Ego-100A.} Across 100 multi-scene episodes (Table~\ref{tab:100a}, Figure~\ref{fig:100a_analysis}; Appendix~\ref{app:qual}), zero-prior \textbf{Ego-chunking} outperforms official two-stage \textbf{FLORA} (given task-name priors) and single-pass \textbf{EgoCaptioner}. Ego-chunking reaches \textbf{52.74 / 59.01\%} $S_{\text{comp}}$ ($+10.75 / +25.20$ over FLORA; $+27.44 / +32.33$ over EgoCaptioner), \textbf{47.81\% Avg Seg-F1} ($+14.64$ and $+30.62$), and \textbf{71.63\% Seg@0.50}. It wins \textbf{83/100} episodes against FLORA ($5.2\times$) and \textbf{90/100} against EgoCaptioner ($10.0\times$) at $0.00\%$ overlap. EgoCaptioner avoids FLORA's $11.31\%$ overlap, but its 240-frame budget throttles 39/100 episodes ($>60$\,s), dropping $S_{\text{comp}}$ from $31.33\%$ to $22.33\%$ and plateauing at $18.79\%$ Avg Seg-F1 even uncapped ($1.83\times$ real-time/GPU). In Stage~2, Qwen4-35B-A3B achieves \textbf{100\%} schema validity and \textbf{77.51\%} interacting-hand accuracy over 842 matched intervals ($+23.33$ over FLORA; $+24.80$ over EgoCaptioner), alongside structured verbs ($56.41\%$ synonym), objects ($63.78\%$), and calibrated confidence (mean $0.943$).

\subsection{Public Cross-Embodiment Benchmark: WGO-Bench}
\label{sec:res_wgo}

Table~\ref{tab:wgo} and Figures~\ref{fig:pipeline_frontier}--\ref{fig:wgo} compare Ego-chunking directly against ten proprietary and open-weight models and specialized pipelines reported by \citet{leng2026flora} on public \textbf{WGO-Bench}. Complete pipeline tables (Refiner, LeRobot annotate, Pegasus 1.5, and API substitution across Gemini backbones) and full $\gamma$ sweeps appear in Appendix~\ref{app:wgo} (Tables~\ref{tab:wgo_pipelines}--\ref{tab:wgo_homer_audit}).

\textbf{Temporal segmentation against frontier models.} Temporal F1@0.75 is deterministic and directly comparable across all rows. Our reproduction closely tracks FLORA's published score: Flora-TempSeg attains $49.2\%$ pure-video ($50.9\%$ with instruction) vs.\ published $50.3\%$. Despite \emph{zero robot training data}, \textbf{Ego-chunking-Ens} achieves \textbf{57.2\%} mean segmentation F1@0.75---leading every evaluated system by \textbf{+6.9 points} over FLORA ($50.3\%$), \textbf{+11.2} over GPT-6 Astra ($46.0\%$), \textbf{+23.5} over GPT-5.6 Sol ($33.7\%$), and $+31.1$ to $+37.7$ over open-weight general models (Kimi K3 $26.1\%$, Qwen3.5-27B $22.4\%$, Qwen3.5-397B $19.5\%$). On human \textbf{HomER} (63.3\% of segments), Ego-chunking-Ens reaches \textbf{34.2\%} ($35.2\%$ at $\gamma{=}0.12$), exceeding GPT-6 Astra ($25.2\%$) by $+9.0$ points and FLORA ($23.9\%$) by $+10.3$. On robotic \textbf{Galaxea}, it reaches \textbf{82.9\%} ($+12.1$ over FLORA; $+35.7$ over Astra), and on external-view \textbf{DROID} ($54.4\%$) it trails only GPT-6 Astra ($65.5\%$) and robot-trained FLORA ($56.1\%$). Single-model 1B Ego-chunking ($51.2\%$; $52.5\%$ at $\gamma{=}0.30$) already surpasses both FLORA and GPT-6 Astra. Without outer-edge snapping (Raw Avg; Table~\ref{tab:wgo_full}), FLORA drops $-5.6$ points ($43.6\%$; $40.8\%$ zero-overlap), whereas Ego-chunking-Ens drops only $-1.6$ to \textbf{55.6\%} ($+11.9$ raw gain; 0 vs.\ 54 overlapping episodes).

\textbf{Captioning, joint annotation, and pipelines.} Zero-shot Qwen4-35B-A3B reaches \textbf{63.3\%} gold-window accuracy (Macro $69.8\%$, $100/100$ valid), closely approaching RL-tuned 27B FLORA ($64.7\%$) and exceeding all open-weight models ($43.7\%$--$50.6\%$) and 5/7 proprietary models. On joint annotation, \textbf{Ego-chunking-Ens + Qwen4} attains \textbf{37.4\%} (Raw $35.5\%$) and \textbf{Ego-chunking Single + Qwen4} reaches \textbf{36.5\%}, beating FLORA ($34.5\%$ published; $34.3\%$ controlled) and ranking second overall behind GPT-6 Astra ($39.0\%$). Because caption accuracy remains below Astra ($77.4\%$) and Gemini 3.8 Flash ($70.9\%$), our joint gains primarily reflect sharper temporal localization. Note that \citet{leng2026flora} judge WGO captions with Gemini 3.5 Flash, whereas our controlled rows apply the same rubric via Qwen4-35B-A3B ($T{=}0$), calibrated by FLORA+Qwen4 ($34.3\%$ vs.\ $34.5\%$). Against complete pipelines (Table~\ref{tab:wgo_pipelines}), Ego-chunking-Ens ($57.2\% / 37.4\%$) outperforms Refiner ($33.4\% / 27.2\%$ Gemini 3.5; $42.0\% / 36.4\%$ Gemini 3.8), LeRobot annotate ($34.3\% / 27.9\%$), Pegasus 1.5 ($27.9\% / 23.3\%$), and EgoCaptioner ($11.2\% / 5.2\%$). On HomER, single-model Ego-chunking leads controlled joint F1 ($17.1\%$ vs.\ $14.0\%$ FLORA); Ego-chunking-Ens matches more intervals ($126$ vs.\ $114$ TP), but phrasing variation on two repetitive episodes triggers 12 rubric rejections ($14.1\%$; Table~\ref{tab:wgo_homer_audit}).

\subsection{Ablations and Diagnostic Analysis}
\label{sec:ablations}
\label{sec:discussion}

\begin{table}[!tb]
\centering
\caption{\textbf{Controlled ablations on Gold-49k.} Groups~(A)--(C) compare variants strictly on the identical \textsc{Val-Unseen} split (1,500 episodes); Group~(D) compares backbone adaptation on the formal test splits. All configurations enforce $0.00\%$ overlap unless noted.}
\label{tab:ablations}
\vspace{2pt}
\scriptsize
\renewcommand{\arraystretch}{0.76}
\setlength{\tabcolsep}{2.5pt}
\resizebox{\columnwidth}{!}{%
\begin{tabular}{@{}llcccc@{}}
\toprule
\textbf{Ablation group} & \textbf{Configuration} & \textbf{B@.25$\uparrow$} & \textbf{B@.50$\uparrow$} & \textbf{Seg75$\uparrow$} & \textbf{AvgF1$\uparrow$} \\
\midrule
\tabgroup{6}{(A) Zero-overlap decoding formulation (5k pilot AF-1C, Val-Unseen)}
Strict disjoint DP & $e_j \le s_i + 0.05$\,s & 48.03 & 68.25 & 68.18 & 62.86 \\
\textbf{Overlap-tolerant DP} & Alg.~\ref{alg:dp_stitch} (0\% ov.) & \ourbest{50.27} & \ourbest{73.63} & \ourbest{75.13} & \ourbest{68.89} \\
\tabgroup{6}{(B) Temporal sampling rate and supervision (5k pilot, Val-Unseen)}
AF-1C (4\,FPS, Soft-NMS) & $\Delta t=0.50$\,s (ov.) & 44.36 & 61.59 & 74.60 & 68.53 \\
AF-1C (8\,FPS, Soft-NMS) & $\Delta t=0.25$\,s (ov.) & 44.71 & 61.68 & \rankfirst{75.56} & \rankfirst{69.14} \\
BoundaryDP (8\,FPS) & w/o Contrastive loss & 46.25 & 68.46 & 66.64 & 62.41 \\
BoundaryDP (8\,FPS) & w/ Contrastive loss & 45.66 & 68.61 & 67.51 & 62.87 \\
BoundaryDP (8\,FPS) & + Verified subset $\mathcal{D}_{\text{ver}}$ & \rankfirst{47.65} & \rankfirst{69.89} & \rankfirst{68.18} & \rankfirst{63.54} \\
\tabgroup{6}{(C) Training data scale: 5k pilot $\to$ full corpus (matched Val-Unseen)}
BoundaryDP (5k pilot) & Peak (0\% ov.) & 45.66 & 68.61 & 67.51 & 62.87 \\
BoundaryDP (36.7k $\mathcal{D}_{\text{ver}}$) & Peak (0\% ov.) & \rankfirst{52.69} & \rankfirst{75.52} & \rankfirst{74.60} & \rankfirst{69.20} \\
AF-1C (5k pilot) & DP-Stitch (0\% ov.) & 50.27 & 73.63 & 75.13 & 68.89 \\
AF-1C (42.6k full) & DP-Stitch (0\% ov.) & \rankfirst{56.20} & \rankfirst{77.75} & \rankfirst{78.79} & \rankfirst{72.81} \\
\tabgroup{6}{(D) Frozen vs.\ selective top-8 adaptation (Test-Seen / Test-Unseen)}
Ego-chunking-Frozen & DP-Stitch (seen) & 56.79 & 76.77 & 78.35 & 72.34 \\
\textbf{Ego-chunking (Top-8)} & DP-Stitch (seen) & \ourbest{57.23} & \ourbest{77.26} & \ourbest{78.87} & \ourbest{72.82} \\
Ego-chunking-Frozen & DP-Stitch (unseen) & 57.36 & 78.02 & \rankfirst{78.66} & 72.61 \\
\textbf{Ego-chunking (Top-8)} & DP-Stitch (unseen) & \ourscore{58.12} & \ourscore{78.10} & \ourscore{78.27} & \ourscore{72.60} \\
\textbf{Ego-chunking-Ens} & WBF-Hybrid (unseen) & \ourbest{58.65} & \ourbest{78.71} & \ourbest{78.71} & \ourbest{73.02} \\
\bottomrule
\end{tabular}%
}
\vspace{-8pt}
\end{table}

\textbf{Component ablations (Table~\ref{tab:ablations}).} (A) Overlap-tolerant DP-Stitch beats strict disjoint DP by \textbf{+6.03 points} Avg Seg-F1 zero-retrain. (B) Decoding at 8 vs.\ 4\,FPS adds $+0.96$ Seg@0.75, while contrastive regularization ($+0.46$) and $\mathcal{D}_{\text{ver}}$ filtering ($+0.67$) sharpen boundaries. (C) Scaling from a 5k pilot to full data adds \textbf{+6.33} (BoundaryDP) and \textbf{+3.92} (AF-1C) on matched \textsc{Val-Unseen}. (D) Selective top-8 adaptation improves seen Avg Seg-F1 ($+0.48$), unseen B@.25 ($+0.76$), and Ego-100C Macro ($+5.05$), while Stage-2 $\mathcal{D}_{\text{ver}}$ refinement lifts Viterbi unseen Avg Seg-F1 by $+3.82$ (Figure~\ref{fig:gold_epochs}b).

\textbf{Specialization vs.\ representation diversity.} Adapting upper blocks on human video sharpens fingertip contact localization ($+5.05$ Ego-100C Macro, $+0.76$ unseen B@.25, best single-model HomER), while mildly specializing away from robotic grippers on DROID ($43.2\%$ adapted vs.\ $55.4\%$ frozen ensemble; Table~\ref{tab:wgo_full}). Fusing adapted and frozen heads in \textbf{Ego-chunking-Ens} reconciles both regimes (HomER $34.2\%$--$35.2\%$, DROID $54.4\%$, Galaxea $82.9\%$).

\textbf{Density shift, efficiency, and metric alignment.} Ego-chunking leads strongly on standard ($\le 15$ segs; $59.83\%$ vs.\ $29.18\%$ on Ego-100A) and moderate ($16$--$30$; $52.44\%$ vs.\ $37.06\%$) regimes, whereas Gold-49k's coarse prior ($7.68$ segs/ep) under-segments rare ultra-dense bursts ($>30$ segs, e.g., 5 factory videos and 8 Gold unseen clips where FLORA's 16\,s window edges $45.07\%$ vs.\ $43.61\%$; Figure~\ref{fig:gold_epochs}c, Table~\ref{tab:gold_strat}); lowering $\gamma$ ($0.40 \to 0.12$) recovers $+6.29$ points Ego-100C Micro without retraining (Table~\ref{tab:100c}). On deployment economics (Figure~\ref{fig:cost}; Appendix~\ref{app:hparams}), \citet{leng2026flora} price frontier API labeling at $\$88.49$/video-hour (GPT-6 Astra), $\$41.70$/h (Claude Opus~5), and $\$8.48$/h (Gemini~3.8 Flash) vs.\ $\$0.72$/h for batched 8$\times$GB300 FLORA. On RTX PRO 5000 GPUs ($\$1.50$/GPU-h), our 1B Stage-1 partitioner consumes only $0.11$ GPU-h/video-h ($\$0.16$/h; $2.4\times$ faster than 9B FLORA and $5.2\times$ faster than EgoCaptioner), and exact zero-overlap intervals reduce measured \texttt{bs=1} Stage-2 runtime by $1.76\times$ ($1.47$ vs.\ $2.59$ GPU-h/h for FLORA+Qwen4)---yielding $\$2.37$/h even unbatched ($37\times$ below Astra) and an estimated $\$0.44$/h under continuous-batching serving ($\sim 200\times$ below Astra) at $52.6\%$ WGO-Bench mean quality ($57.2\%$ Seg@0.75). Finally, FLORA's higher Ego-100A Token-F1 ($62.09\%$ vs.\ $41.91\%$) despite $-23.33$ points lower hand accuracy reflects terse-clause style and task-prior mismatch ($7.7$ vs.\ $12.1$ words; EgoCaptioner's $41.4$-word prose scores $16.32\%$); under controlled rubric judging on WGO-Bench (Table~\ref{tab:wgo}), Ego-chunking leads Joint F1@0.75 ($+3.1$ snapped, $+5.5$ raw).

\begin{figure*}[t]
    \centering
    \includegraphics[width=0.96\textwidth]{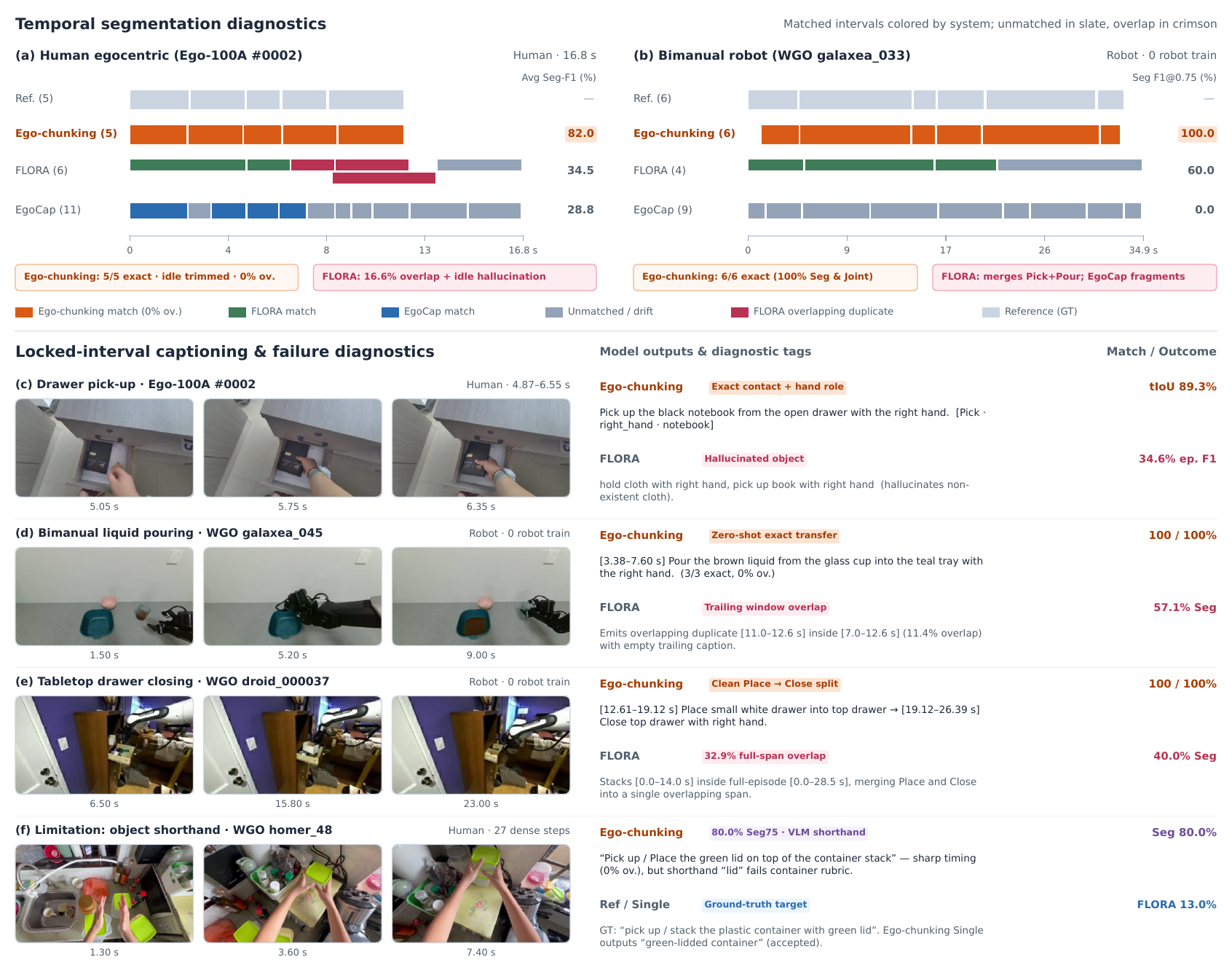}
    \vspace{-6pt}
    \caption{\textbf{Qualitative comparison and failure diagnostics across human and robot manipulation.} \textbf{(a--b)} Aligned temporal partitions on human Ego-100A \texttt{\#0002} and bimanual robot WGO \texttt{galaxea\_033} (zero robot training data): Ego-chunking recovers exact zero-overlap spans while FLORA emits overlapping duplicates and EgoCaptioner over-fragments. \textbf{(c--e)} Real-frame caption comparisons showing clean hand/object grounding and zero-shot robot transfer vs.\ FLORA hallucinations and full-span overlaps. \textbf{(f)} Transparent failure mode on \texttt{homer\_48}: despite $80.0\%$ Seg@0.75 (vs.\ FLORA $13.0\%$), Stage-2 VLM object shorthand (\emph{``green lid''} vs.\ \emph{``green-lidded container''}) triggers rubric rejection (Table~\ref{tab:wgo_homer_audit}). Additional multi-embodiment episodes appear in Figure~\ref{fig:embodiment_gallery}.}
    \label{fig:qual_main}
    \vspace{-6pt}
\end{figure*}

\textbf{Qualitative diagnostics (Figure~\ref{fig:qual_main}).} Paired visual inspection confirms the quantitative trends. On human Ego-100A \texttt{\#0002} and bimanual robot \texttt{galaxea\_033} (panels~a--b), Ego-chunking aligns every atomic action cleanly with $0.0\%$ overlap and trims the $5$\,s idle tail within $0.02$\,s, whereas FLORA duplicates \emph{Close drawer} across overlapping windows, hallucinates a non-existent cloth (panel~c), and stacks full-span overlapping proposals on \texttt{galaxea\_045} and \texttt{droid\_000037} (panels~d--e). Panel~(f) highlights our primary remaining Stage-2 bottleneck on dense \texttt{homer\_48}: Ego-chunking localizes $80.0\%$ of intervals accurately (vs.\ $13.0\%$ for FLORA), yet single-pass VLM object shorthand (\emph{``green lid''} for a green-lidded box) causes strict text-rubric rejections despite visually faithful segmentation. Additional multi-embodiment episodes appear in Appendix~\ref{app:qual} (Figures~\ref{fig:embodiment_gallery}--\ref{fig:qual}).

\section{Conclusion and Limitations}
\label{sec:conclusion}

We presented \textbf{Ego-chunking}, a frequency-decoupled framework for untrimmed egocentric video partitioning and open-vocabulary annotation. Separating high-frequency kinematic boundary perception from sparse global semantic reasoning avoids both cross-window overlap and frame-budget aliasing. Across 3,804 test episodes spanning unseen tasks, multi-scene transfer, and public WGO-Bench (\emph{zero robot training data}), Ego-chunking guarantees $0.0\%$ overlap while outperforming 9B baselines in accuracy, speed, and joint F1---setting a new WGO-Bench segmentation state of the art ($57.2\%$, ahead of FLORA $50.3\%$, GPT-6 Astra $46.0\%$, and Refiner $42.0\%$).

\textbf{Limitations and future work.} Future work targets: (1) density-conditioned decoding for rare ultra-dense ($>30$-action) bursts without tuning $\gamma$; (2) extending our single-track zero-overlap subtask partitioner ($3$--$10$\,s spans for VLA data engines) to concurrent multi-track dexterous primitive annotation ($0.6$\,s median, as in EgoActionBench; \citealp{shen2026egoactionbench}) by running independent \texttt{DP-Stitch} decoders across dedicated \texttt{left}, \texttt{right}, and \texttt{both} hand tracks at higher frame rates; and (3) joint human--robot training, phrasing-consistent captioning, and downstream policy training audits.

\section*{Broader Impact}
This work improves automated temporal partitioning and annotation for egocentric manipulation corpora used in embodied AI and robotics foundation models. Replacing 9B autoregressive video segmenters with a 1B visual-kinematic partitioner ($2.4\times$ higher throughput, $9\times$ fewer parameters) reduces the computational and energy cost of large-scale data engines while eliminating overlapping timeline artifacts. Because first-person recordings captured in homes and workplaces may incidentally contain bystanders or private information, practical deployments and dataset releases should follow standard privacy practices, including informed consent, face and screen anonymization, and access-controlled governance.

\bibliographystyle{plainnat}
\begingroup
\setlength{\bibsep}{3.2pt plus 0.4pt}
\raggedright
\bibliography{references}
\endgroup

\newpage
\appendix
\onecolumn

\section{Slice-Conditioned VLM Prompt Contract and Schema Verifier}
\label{app:prompt}

Stage~2 supplies the full egocentric episode sampled at 2\,FPS (with native \texttt{Qwen4VLProcessor} temporal frame markers \texttt{<t seconds>}) together with the locked Stage-1 intervals $\mathcal{P} = \{(s_k, e_k)\}_{k=1}^K$ in a single multimodal forward pass (with explicit chain-of-thought reasoning disabled for deterministic JSON emission). Below is the exact system and user prompt specification:

\begin{quote}\footnotesize\ttfamily
\textbf{[System Prompt]}\\
You are an embodied-intelligence video action annotator. Given an egocentric video, its pre-segmented time slices, and an optional task metadata prior, label the action occurring inside each provided slice. Video evidence overrides the prior on conflict; use the prior only when the video is ambiguous. Output only one valid JSON (json) object in English with no explanations, reasoning, or Markdown.

\medskip
\textbf{[User Prompt Template]}\\
Analyze the egocentric video (timeline [0.0, \{duration\}]s) and annotate all \{n\_slices\} locked time slices below in one pass.\\
LOCKED SLICES (seconds): \{slices\_json\}\\
Return only one valid JSON object with this exact shape: \{"segments": [\{"start\_s": 0.0, "end\_s": 2.0, "open\_action": "Lift", "action\_description\_en": "Lift the connected medicine boxes with both hands", "interacting\_hand": "both", "target\_object\_class": "box", "confidence": 0.9\}]\}\\
SLICE RULES:\\
- Output exactly \{n\_slices\} segments in the same order, copying each start\_s and end\_s verbatim. Do not add, drop, merge, split, or change any timestamp.\\
- Describe only the dominant action inside [start\_s, end\_s]. Use surrounding video only as context (e.g., object identity or occurrence order), never to include actions outside the slice.\\
LABELING RULES:\\
- open\_action: one English base-form TitleCase verb (e.g., Pick, Lift, Place, Open, Close, Align, Fold, Walk). No object names or phrasal verbs. Use "Unknown" only if no meaningful visible action exists; then action\_description\_en must be "".\\
- action\_description\_en: one concise English description of the single atomic action in [start\_s, end\_s] (do not combine consecutive actions with "and").\\
- interacting\_hand: exactly one of ["left\_hand", "right\_hand", "both", "none"].\\
- target\_object\_class: concise lower-case object class, null if no object, or "unknown" only if genuinely unclear.\\
- confidence: number in [0, 1] that a reviewer accepts the segment unchanged (0.8-1.0 clear; 0.6-0.79 mild occlusion/drift/ambiguity; <0.6 poor evidence).\\
- Every segment must contain exactly the 7 keys above and nothing else.
\end{quote}

\paragraph{Deterministic Structural Verification and Bounded Self-Correction.}
Each VLM output is parsed after stripping optional Markdown code fences or reasoning tags and verified deterministically against eight invariants: (i) exact top-level container \texttt{\{"segments"\}}; (ii) exact cardinality $K$; (iii) exact 7-key field equality per segment; (iv) numeric boundary drift $\le 0.05$\,s (snapped to bit-exact Stage-1 timestamps); (v) single-word TitleCase verb format (\texttt{\^{}[A-Z][a-z]+\$}) with mutual consistency for \texttt{"Unknown"}; (vi) membership in the four-class interacting-hand vocabulary; (vii) lowercase string or \texttt{null} object class; and (viii) numeric confidence in $[0,1]$. On any violation, the verifier returns up to 12 exact diagnostic error strings in a follow-up self-correction turn (Attempt~2, greedy decoding), with a final low-temperature fallback ($T=0.3$, top-$p=0.85$) if needed. Across all 100 Ego-100A episodes, 98 pass on Attempt~1, 2 pass on Attempt~2, and 0 fail; across all 300 Ego-chunking WGO-Bench annotation runs (Track~2 and Track~3), 300/300 pass.

\clearpage
\section{Training Hyperparameters, Compute Budget, and Reproducibility Details}
\label{app:hparams}

\begin{table}[H]
\centering
\caption{Complete training, evaluation, and deployment specifications across frozen-backbone training, selective top-8 adaptation, official \texttt{Flora-TempSeg} reproduction, and Stage~2 \texttt{Qwen4-35B-A3B} annotation.}
\label{tab:hparams}
\vspace{2pt}
\scriptsize
\renewcommand{\arraystretch}{0.86}
\setlength{\tabcolsep}{3.5pt}
\begin{tabular}{@{} >{\raggedright\arraybackslash}p{3.4cm} >{\raggedright\arraybackslash}p{3.4cm} p{9.6cm}@{}}
\toprule
\textbf{Stage / Experiment} & \textbf{Compute \& Runtime} & \textbf{Key Hyperparameters \& Verification} \\
\midrule
Backbone Feature Extraction (Frozen Baseline) & 16$\times$ RTX PRO 5000 (3.78\,h) & 49,094 episodes @ 8\,FPS, $384{\times}384$ full-frame resize, \texttt{V-JEPA 2.1 ViT-g} BF16, 0 errors \\
Frozen-Backbone Head Suite (16 Configurations) & 16$\times$ RTX PRO 5000 (2.7\,h) & AdamW, cosine LR, 25--40 epochs, BS=32, $D_h\in\{512,768\}$, difference radii $(1,2,4,8,12)$ \\
Selective Top-8 Adaptation (Ego-chunking) & 32$\times$ RTX PRO 5000 (15.3\,h); Peak 20.1/72\,GiB & Freeze patch embedder + blocks 0--31 (\texttt{no\_grad} chunking); unfreeze blocks 32--39 (202.0M) + residual spatial attention pool (0.36M) + \texttt{HybridSlicingNet} (38.2M) with non-reentrant checkpointing; 4 epochs (Ep~1--2 full 42.6k $\to$ 45.1k with $1.5\times$ dense $\ge 12$-seg oversampling; Ep~3--4 verified $\mathcal{D}_{\text{ver}}$ 36.7k $\to$ 38.7k); zero-padded variable windows $\le 8$ clips (64\,s, boundary-centered $p{=}0.70$ for $>64$\,s), jittered length-bucketed DDP sampling, effective BS=64 (\texttt{grad\_accum}=2); LR: backbone $2{\times}10^{-5}$, head $5{\times}10^{-5}$, spatial pool $1{\times}10^{-4}$ \\
\texttt{Flora-TempSeg} Gold-49k + Ego-100C Eval & 32$\times$ RTX PRO 5000 (30.9\,m) & Official FP32 LoRA (496/496 tensors exact) + FP32 GDN (48/48 tensors exact), SHA256 manifest 8/8 verified, \texttt{human\_16s\_4hz} ($160{\times}224$ grid), 3,604/3,604 episodes (0 errors), peak 18.31\,GiB \\
Stage~2 Ego-100A \texttt{Qwen4-35B-A3B} & 16$\times$ RTX PRO 5000 ($\sim$15\,m) & 8$\times$ 2-GPU replicas (51.1/53.2\,GiB), BF16, \texttt{transformers==5.26.0}, 2\,FPS with native timestamp markers, greedy decode, median 34.0\,s/video (15.6\,tok/s) \\
WGO-Bench Official 3-Track Eval & 16$\times$ RTX PRO 5000 (0 errors) & 100 episodes / 743 GT segments; Track~1: 5 Ego-chunking variants $\times$ 5 $\gamma$ values (25 configs) + 4 \texttt{Flora-TempSeg} settings (\texttt{human} on HomER, \texttt{yam} on DROID/Galaxea, 2.62--2.64$\times$ RT/GPU); Tracks~2--3: 400 video annotation runs via \texttt{Qwen4-35B-A3B} + 1,633 text-only WGO rubric judgments ($T{=}0$) \\
\texttt{EgoCaptioner} (9B) WGO + Ego-100A Eval & 16$\times$ RTX PRO 5000 (0 errors) & Official \texttt{Vickyinmyheart824/EgoCaptioner} (Qwen3.5-9B SFT+GRPO, BF16, official \texttt{full.txt} prompt, 4\,FPS, 240-frame cap, $T{=}1.0$, top-$p{=}0.95$, top-$k{=}20$, seed~42; PyAV fallback for AV1 Galaxea), 200/200 episodes valid ($1.83$--$1.85\times$ RT/GPU) + 118 text-only WGO rubric judgments ($T{=}0$) \\
\bottomrule
\end{tabular}
\end{table}

\paragraph{Annotation Cost and GPU-Hour Accounting (Figure~\ref{fig:cost}).}
{\small To enable transparent deployment comparisons alongside \citet{leng2026flora}, Figure~\ref{fig:cost}a reports WGO-Bench three-metric mean quality $\frac{1}{3}(\text{Seg}@0.75 + \text{Gold-Window Cap} + \text{Joint}@0.75)$ against cost per source-video hour. Proprietary maximum-effort API rates (GPT-6 Astra $\$88.49$/h, Claude Opus~5 $\$41.70$/h, Gemini~3.8 Flash $\$8.48$/h) and FLORA's batched 8$\times$GB300 estimate ($\$0.72$/h at $\$10$/GPU-h) are taken directly from \citet{leng2026flora} (Appendix~D). For Ego-chunking, we report both (i) \emph{directly measured unbatched deployment} on RTX PRO 5000 GPUs priced at $\$1.50$/GPU-h (Stage~1: $0.105$--$0.110$ GPU-h/video-h at $9.5\times$ real-time/GPU, or $\$0.16$/h; Stage~2 \texttt{Qwen4-35B-A3B} via unbatched \texttt{bs=1} HuggingFace \texttt{transformers} over 2-GPU replicas on WGO-Bench: $3{,}283$\,s wall time for $4{,}457.3$\,s video $= 1.473$ GPU-h/video-h, vs.\ $2.586$ GPU-h/video-h for \texttt{FLORA+Qwen4} on the identical runner, totaling $1.58$ GPU-h/video-h or $\$2.37$/h, already $37\times$ below Astra), and (ii) \emph{batched production serving}, where continuous-batching vLLM inference on the 3B-active MoE Stage-2 model ($\approx 8\times$ throughput over unbatched \texttt{bs=1} HF over our measured Ego-100A footprint of $0.542$\,M input and $0.056$\,M output tokens per video-hour, cf.\ FLORA's \texttt{bs=16} serving model) yields $0.110 + 0.184 = 0.294$ GPU-h/video-h, or $\$0.44$/h ($\sim 200\times$ below Astra).\par}

\vspace{-4pt}
\section{Flora-TempSeg Duration-Cap Audit and Stratified Gold-49k Diagnostics}
\label{app:flora_cap}

{\small To confirm that lifting \texttt{Flora-TempSeg}'s 120\,s demo limit did not degrade its Gold-49k accuracy, Table~\ref{tab:flora_cap} compares $\le 120$\,s episodes (native demo range) against $>120$\,s episodes. \texttt{Flora-TempSeg} actually attains $+4.86$\,pt higher Avg Seg-F1 on $>120$\,s episodes than on $\le 120$\,s episodes on \textsc{Test-Unseen}, confirming clean sliding-window behavior. Table~\ref{tab:gold_strat} further reports full duration- and density-stratified diagnostics on \textsc{Test-Unseen}.\par}

\begin{table}[H]
\centering
\caption{\texttt{Flora-TempSeg} (9B, native raw output) stratified by the 120\,s demo cap on Gold-49k formal test splits.}
\label{tab:flora_cap}
\vspace{1pt}
\scriptsize
\renewcommand{\arraystretch}{0.86}
\resizebox{\textwidth}{!}{%
\begin{tabular}{@{}llcccccccc@{}}
\toprule
\textbf{Split} & \textbf{Duration Subset} & \textbf{Episodes} & \textbf{B@.25} & \textbf{B@.50} & \textbf{Seg50} & \textbf{Seg75} & \textbf{AvgF1} & \textbf{CntBias} & \textbf{Ov. (\%)} \\
\midrule
\textsc{Test-Seen} & $\le 120$\,s (native range) & 1,421 & 18.92 & 34.13 & 63.76 & 30.30 & 33.74 & -0.50 & 11.68 \\
\textsc{Test-Seen} & $> 120$\,s (cap lifted) & 79 & 24.17 & 36.84 & 52.13 & 29.13 & 30.42 & +3.90 & 6.51 \\
\textsc{Test-Unseen} & $\le 120$\,s (native range) & 1,912 & 19.32 & 34.08 & 62.37 & 28.89 & 32.55 & -0.53 & 10.84 \\
\textsc{Test-Unseen} & $> 120$\,s (cap lifted) & 92 & 30.62 & 44.44 & 60.61 & 37.21 & 37.41 & -0.26 & 6.49 \\
\bottomrule
\end{tabular}%
}
\end{table}

\begin{table}[H]
\centering
\caption{Stratified \textsc{Test-Unseen} diagnostics (2,004 episodes): Ego-chunking (Single, \texttt{DP-Stitch}, 0\% overlap) vs.\ \texttt{Flora-TempSeg} (raw, 10.6\% overlap). On the 8 ultra-dense ($>30$-segment) episodes, FLORA's local 16\,s window avoids count saturation.}
\label{tab:gold_strat}
\vspace{1pt}
\scriptsize
\renewcommand{\arraystretch}{0.86}
\setlength{\tabcolsep}{3.5pt}
\resizebox{\textwidth}{!}{%
\begin{tabular}{@{}lccccccccc@{}}
\toprule
\textbf{Stratum (\textsc{Test-Unseen})} & \textbf{$N$} & \textbf{Ego-chunking B@.50} & \textbf{Flora B@.50} & \textbf{Ego-chunking Seg50} & \textbf{Flora Seg50} & \textbf{Ego-chunking AvgF1} & \textbf{Flora AvgF1} & \textbf{Ego-chunking Bias} & \textbf{Flora Bias} \\
\midrule
Short ($<30$\,s) & 644 & \textbf{84.43} & 41.44 & \textbf{92.57} & 63.02 & \textbf{72.73} & 32.60 & \textbf{-0.11} & -0.67 \\
Medium (30--90\,s) & 1,200 & \textbf{78.28} & 32.60 & \textbf{91.76} & 62.50 & \textbf{74.63} & 32.48 & \textbf{-0.40} & -0.53 \\
Long ($>90$\,s) & 160 & \textbf{67.91} & 37.74 & \textbf{80.86} & 59.70 & \textbf{62.17} & 35.82 & -2.51 & \textbf{+0.22} \\
\midrule
Standard ($\le 15$ segs) & 1,939 & \textbf{78.77} & 34.02 & \textbf{91.56} & 62.78 & \textbf{73.84} & 33.04 & \textbf{-0.30} & -0.42 \\
Moderate (16--30 segs) & 57 & \textbf{74.26} & 36.65 & \textbf{86.25} & 54.05 & \textbf{65.65} & 28.16 & -3.09 & \textbf{-3.04} \\
Ultra-Dense ($>30$ segs) & 8 & \textbf{67.09} & 63.67 & 61.96 & \textbf{65.74} & 43.61 & \textbf{45.07} & -23.62 & \textbf{-6.50} \\
\bottomrule
\end{tabular}%
}
\end{table}

\clearpage
\section{Multi-Embodiment Gallery, 8-Scene Breakdown, and Timelines}
\label{app:qual}

\begin{figure}[H]
    \centering
    \includegraphics[width=0.98\textwidth]{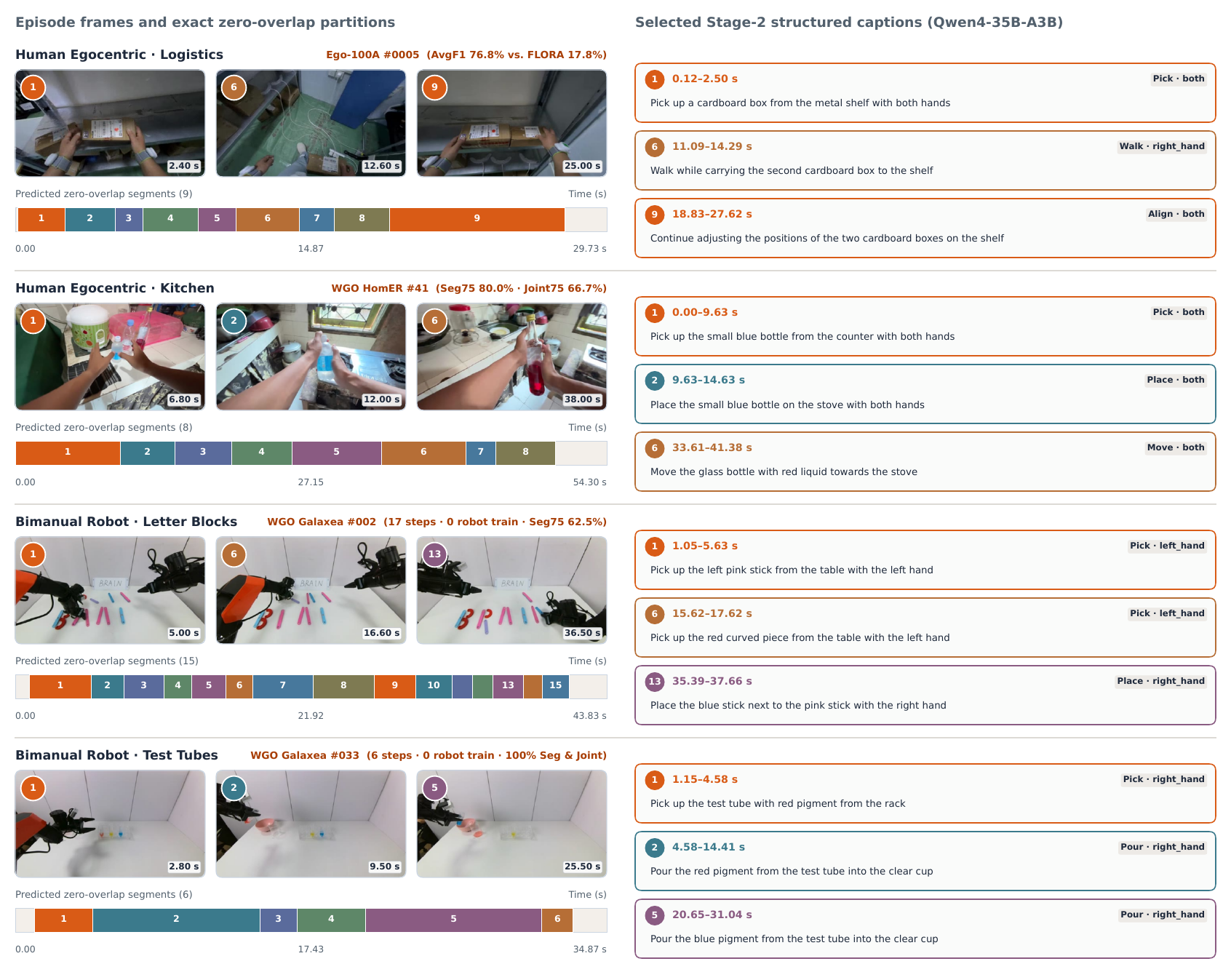}
    \vspace{-6pt}
    \caption{\textbf{Multi-embodiment episode gallery (real keyframes, exact zero-overlap partitions, and Stage-2 structured tuples).} Left: three decoded keyframes with circled segment indices aligned to Ego-chunking's zero-overlap timeline. Right: corresponding Qwen4-35B-A3B structured captions (\texttt{Verb · Hand} badges). Trained solely on human video, Ego-chunking generalizes zero-shot to both dense 17-step (\texttt{galaxea\_002}) and 6-step (\texttt{galaxea\_033}) bimanual robot tasks.}
    \label{fig:embodiment_gallery}
    \vspace{-4pt}
\end{figure}

\begin{figure}[H]
    \centering
    \includegraphics[width=0.96\textwidth]{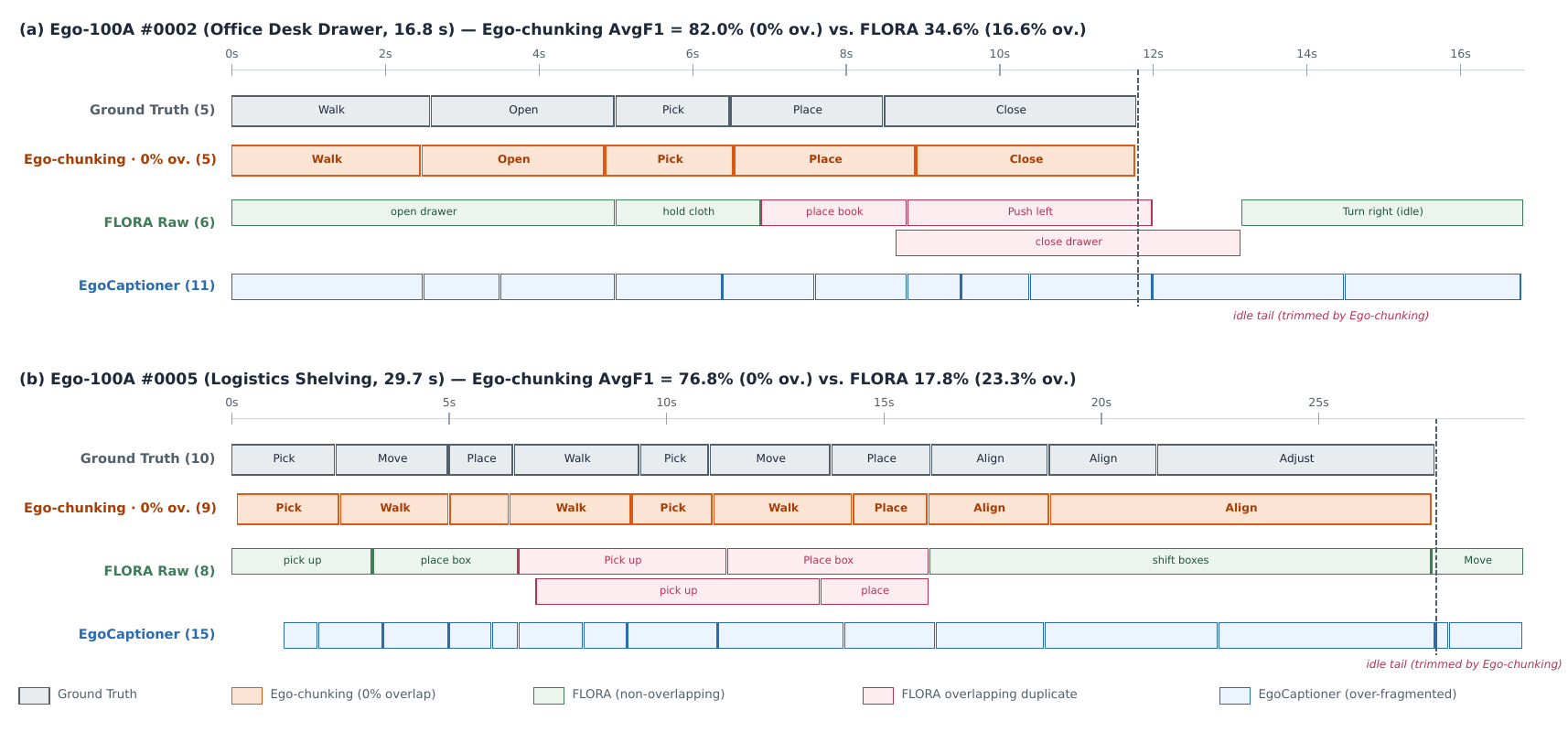}
    \vspace{-6pt}
    \caption{\textbf{Detailed four-track timelines on Ego-100A \texttt{\#0002} and \texttt{\#0005}.} On \texttt{\#0002} (16.8\,s), Ego-chunking matches all 5 ground-truth steps (80.7--95.3\% tIoU, 0\% overlap) and trims the 5\,s idle tail within 0.02\,s, whereas FLORA merges \emph{Walk+Open}, duplicates \emph{Close drawer} across overlapping lanes (coral), and hallucinates an idle-tail action, while EgoCaptioner over-fragments into 11 verbose spans. On \texttt{\#0005} (29.7\,s), Ego-chunking tracks 9/10 shelving steps (76.8\% Avg Seg-F1) vs.\ FLORA's overlapping duplicates (23.3\% overlap, 17.8\% Avg Seg-F1) and EgoCaptioner's 15 fragments.}
    \label{fig:qual}
    \vspace{-4pt}
\end{figure}

Figure~\ref{fig:embodiment_gallery} presents a full-page gallery of Ego-chunking outputs across four diverse scenes and embodiments (human logistics, human kitchen, bimanual letter-block manipulation, and bimanual pigment pouring, all with zero robot training data and exact $0.0\%$ overlap). Figure~\ref{fig:qual} compares complete four-track timelines (Ground Truth, Ego-chunking, FLORA, and EgoCaptioner) on Ego-100A \texttt{\#0002} and \texttt{\#0005}, Table~\ref{tab:100a_scenes} reports per-scene results across all 8 scenes of Ego-100A, and Table~\ref{tab:case0002} displays verbatim segment-level annotations on \texttt{\#0002}.

\clearpage

\begin{table}[H]
\centering
\caption{Per-scene breakdown on Ego-100A (100 episodes): Ego-chunking (0.00\% overlap across every scene) vs.\ official two-stage FLORA (raw).}
\label{tab:100a_scenes}
\vspace{2pt}
\scriptsize
\renewcommand{\arraystretch}{0.86}
\resizebox{\textwidth}{!}{%
\begin{tabular}{@{}lccccccc@{}}
\toprule
\textbf{Scene} & \textbf{Episodes} & \textbf{Ego-chunking AvgF1} & \textbf{FLORA AvgF1} & \textbf{$\Delta$ AvgF1} & \textbf{Ego-chunking $S_{\text{comp}}$} & \textbf{FLORA $S_{\text{comp}}$} & \textbf{FLORA Ov. (\%)} \\
\midrule
Home & 17 & \textbf{66.15} & 34.37 & +31.78 & \textbf{70.40} & 40.41 & 8.66 \\
Hotel & 17 & \textbf{62.36} & 26.09 & +36.27 & \textbf{62.43} & 30.61 & 12.43 \\
Retail & 16 & \textbf{60.18} & 28.40 & +31.78 & \textbf{58.33} & 29.95 & 7.61 \\
Office & 17 & \textbf{57.21} & 28.78 & +28.43 & \textbf{51.89} & 26.43 & 13.42 \\
Automotive & 3 & \textbf{57.14} & 51.20 & +5.94 & \textbf{74.42} & 59.09 & 14.56 \\
Logistics & 8 & \textbf{46.96} & 28.94 & +18.02 & \textbf{54.72} & 38.39 & 17.28 \\
Education & 17 & \textbf{45.33} & 35.48 & +9.85 & \textbf{48.18} & 42.80 & 10.73 \\
Factory & 5 & 30.46 & \textbf{38.18} & -7.72 & 42.69 & \textbf{53.38} & 11.57 \\
\bottomrule
\end{tabular}%
}
\end{table}

\begin{table}[H]
\centering
\caption{Verbatim side-by-side segment comparison on Ego-100A \texttt{\#0002} (Office Desk Drawer, duration 16.83\,s). Ego-chunking achieves 82.00\% Avg Seg-F1 with 0.00\% overlap and 80.7--95.3\% tIoU across all 5 steps; FLORA obtains 34.55\% Avg Seg-F1 with 16.60\% overlap.}
\label{tab:case0002}
\vspace{2pt}
\scriptsize
\renewcommand{\arraystretch}{0.86}
\begin{tabular}{@{}p{4.7cm}p{5.8cm}p{5.3cm}@{}}
\toprule
\textbf{Ground Truth (5 segs, active 0.0--11.8\,s)} & \textbf{Ego-chunking (Ours, 5 segs, 0.00\% ov.)} & \textbf{Official FLORA (6 segs, 16.60\% ov.)} \\
\midrule
\texttt{[0.00, 2.60]} \emph{Walks to the table.} (\texttt{walk}, \texttt{unknown}, \texttt{table}) & \texttt{[0.00, 2.48]} \textbf{Walk} (\texttt{none}, \texttt{cabinet}, tIoU 95.3\%): \emph{Walk towards the desk cabinet in the office} & \texttt{[0.00, 5.00]} \emph{open drawer with left hand} (merges Walk + Open) \\
\texttt{[2.60, 5.00]} \emph{Left hand opens drawer.} (\texttt{open}, \texttt{left\_hand}, \texttt{drawer}) & \texttt{[2.48, 4.87]} \textbf{Open} (\texttt{left\_hand}, \texttt{drawer}, tIoU 90.0\%): \emph{Open the top drawer of the desk cabinet with the left hand} & \emph{(merged into \texttt{[0.00, 5.00]} above)} \\
\texttt{[5.00, 6.50]} \emph{Right hand picks up the book.} (\texttt{pick\_up}, \texttt{right\_hand}, \texttt{book}) & \texttt{[4.87, 6.55]} \textbf{Pick} (\texttt{right\_hand}, \texttt{notebook}, tIoU 89.3\%): \emph{Pick up the black notebook from the open drawer with the right hand} & \texttt{[5.00, 6.90]} \emph{hold cloth with right hand, pick up book with right hand} (hallucinated cloth) \\
\texttt{[6.50, 8.50]} \emph{Right hand places the book on the desk.} (\texttt{place}, \texttt{right\_hand}, \texttt{book}) & \texttt{[6.55, 8.92]} \textbf{Place} (\texttt{right\_hand}, \texttt{notebook}, tIoU 80.7\%): \emph{Place the black notebook on the desk surface with the right hand} & \texttt{[6.90, 8.80]} \emph{place book on desk with right hand} \\
\texttt{[8.50, 11.80]} \emph{Push the left drawer of the desk closed with the left hand.} (\texttt{close}, \texttt{left\_hand}, \texttt{drawer}) & \texttt{[8.92, 11.78]} \textbf{Close} (\texttt{left\_hand}, \texttt{drawer}, tIoU 86.7\%): \emph{Close the open drawer with the left hand} & \texttt{[8.65, 13.15]} \textbf{[OVERLAP]} \emph{close drawer with left hand} \newline \texttt{[8.80, 12.00]} \textbf{[OVERLAP]} \emph{Push the left drawer of the desk to close with the left hand.} \\
\emph{(idle tail 11.80--16.83\,s trimmed)} & \emph{(idle tail 11.78--16.83\,s cleanly trimmed)} & \texttt{[13.15, 16.83]} \emph{Turn to the right in front of the window with blinds.} (spurious tail) \\
\bottomrule
\end{tabular}
\end{table}

\clearpage
\section{WGO-Bench Pipeline Comparison, Granularity Sweep, and Rubric Audit}
\label{app:wgo}

Table~\ref{tab:wgo_pipelines} integrates FLORA's complete pipeline and backbone comparisons \citep{leng2026flora} alongside EgoCaptioner and Ego-chunking. Consistent with \citet{leng2026flora}, API pipeline rankings depend strongly on the generation backbone: Refiner's mean Joint F1 rises from $27.2\%$ (Gemini 3.5 Flash) to $36.4\%$ (Gemini 3.8 Flash), while substituting API models into FLORA's workflow drops segmentation to $19.4\%$--$21.2\%$, confirming that trained boundary localization—rather than prompting alone—drives performance. Across all evaluated backbones and pipelines, \textbf{Ego-chunking-Ens} achieves the highest segmentation F1 ($57.2\%$, exceeding Refiner+Gemini-3.8 by $+15.2$ points and FLORA by $+6.9$ points) and highest joint F1 ($37.4\%$).

\begin{table}[H]
\centering
\caption{\textbf{WGO-Bench complete pipeline and backbone comparison.} Subset scores and equal-weight averages (\%, $\uparrow$). Reference pipeline rows---Common pipeline, Refiner \citep{macrodata2026refiner}, LeRobot annotate \citep{lerobot2026v060}, FLORA API substitution, Pegasus~1.5 \citep{twelvelabs2026pegasus15}, and trained FLORA---are compiled from \citet{leng2026flora} (Appendix~B). $^{\dagger}$Controlled evaluations using Qwen4-35B-A3B and the public WGO text-only rubric; Ego-chunking uses zero robot training data and enforces $0.0\%$ overlap.}
\label{tab:wgo_pipelines}
\vspace{3pt}
\footnotesize
\renewcommand{\arraystretch}{0.90}
\setlength{\tabcolsep}{4.0pt}
\resizebox{\textwidth}{!}{%
\begin{tabular}{@{}llrrrrrrrrrrrr@{}}
\toprule
& & \multicolumn{4}{c}{\shortstack{\textbf{Segmentation}\\F1@0.75 $\uparrow$}} &
  \multicolumn{4}{c}{\shortstack{\textbf{Captioning}\\Gold-window acc.\ $\uparrow$}} &
  \multicolumn{4}{c}{\shortstack{\textbf{Joint annotation}\\Semantic F1@0.75 $\uparrow$}} \\
\cmidrule(lr){3-6}\cmidrule(lr){7-10}\cmidrule(l){11-14}
\textbf{Pipeline} & \textbf{Backbone} & HomER & DROID & Galax. & \textbf{Avg} &
  HomER & DROID & Galax. & \textbf{Avg} &
  HomER & DROID & Galax. & \textbf{Avg} \\
\midrule
\tabgroup{14}{Shared API backbone: Gemini 3.5 Flash}
Common pipeline        & Gemini 3.5 Flash & 13.2 & 28.6 & 34.0 & 25.3 & 55.7 & 56.7 & 59.3 & 57.2 & 10.7 & 19.7 & 26.4 & 18.9 \\
Refiner                & Gemini 3.5 Flash & 22.0 & 31.4 & 46.9 & 33.4 & 57.7 & 65.3 & 69.9 & 64.3 & 15.8 & 26.5 & 39.4 & 27.2 \\
LeRobot annotate       & Gemini 3.5 Flash & 14.2 & 28.3 & 31.0 & 24.5 & 47.9 & 34.7 & 41.5 & 41.4 & 8.0  & 20.3 & 22.9 & 17.1 \\
FLORA (API subst.)     & Gemini 3.5 Flash & ---  & ---  & ---  & 19.4 & ---  & ---  & ---  & 52.1 & ---  & ---  & ---  & 11.1 \\
\tabgroup{14}{Shared API backbone: Gemini 3.8 Flash}
Common pipeline        & Gemini 3.8 Flash & 23.9 & 30.8 & 24.5 & 26.4 & 63.0 & 70.0 & 79.7 & 70.9 & 20.6 & 23.7 & 20.9 & 21.7 \\
Refiner                & Gemini 3.8 Flash & 26.3 & 48.2 & 51.5 & 42.0 & 60.0 & \rankfirst{72.7} & \rankfirst{88.6} & \rankfirst{73.8} & \rankfirst{20.7} & \rankfirst{41.0} & 47.6 & 36.4 \\
LeRobot annotate       & Gemini 3.8 Flash & 18.7 & 35.2 & 48.9 & 34.3 & 58.7 & 49.3 & 52.0 & 53.3 & 14.1 & 28.7 & 40.9 & 27.9 \\
FLORA (API subst.)     & Gemini 3.8 Flash & 12.3 & 18.1 & 33.1 & 21.2 & 56.6 & \rankfirst{72.7} & 87.0 & 72.1 & 9.9  & 13.2 & 26.1 & 16.4 \\
\tabgroup{14}{Model-specific and trained annotation pipelines}
Pegasus 1.5            & Pegasus 1.5      & 10.7 & 44.8 & 28.1 & 27.9 & 48.1 & 52.7 & 49.6 & 50.1 & 8.8  & 34.0 & 27.1 & 23.3 \\
EgoCaptioner$^{\dagger}$ & Qwen3.5 9B     & 15.5 & 2.7  & 15.4 & 11.2 & ---  & ---  & ---  & ---  & 7.8  & 0.0  & 7.7  & 5.2  \\
FLORA                  & Qwen3.5 9B / 27B & 23.9 & \rankfirst{56.1} & 70.8 & 50.3 & \rankfirst{64.0} & 55.3 & 74.8 & 64.7 & 17.9 & 32.5 & 53.1 & 34.5 \\
\midrule
\textbf{Ego-chunking (Single)}$^{\dagger}$ & V-JEPA 1B / Qwen4 & \ourscore{31.5} & \ourscore{43.2} & \ourscore{79.0} & \ourscore{51.2} & \ourscore{52.6} & \ourscore{62.7} & \ourscore{74.8} & \ourscore{63.3} & \ourscore{17.1} & \ourscore{30.0} & \ourscore{62.2} & \ourscore{36.5} \\
\textbf{Ego-chunking-Ens}$^{\dagger}$      & V-JEPA Ens / Qwen4 & \ourbest{34.2}  & \ourscore{54.4} & \ourbest{82.9}  & \ourbest{57.2}  & \ourscore{52.6} & \ourscore{62.7} & \ourscore{74.8} & \ourscore{63.3} & \ourscore{14.1} & \ourscore{33.8} & \ourbest{64.2}  & \ourbest{37.4} \\
\bottomrule
\end{tabular}%
}
\end{table}

Figure~\ref{fig:wgo} in the main text visualizes subset performance, the granularity sensitivity curve over $\gamma \in \{0.40, 0.30, 0.25, 0.18, 0.12\}$, and topological overlap prevalence: across \emph{every} tested $\gamma$, \textbf{Ego-chunking-Ens} exceeds FLORA's published $50.3\%$ ($51.02\%$--$57.18\%$ snapped; $51.80\%$--$55.56\%$ raw) and GPT-6 Astra's $46.0\%$, while outperforming both FLORA ($24.71\%$ raw / $21.99\%$ zero-overlap) and GPT-6 Astra ($25.2\%$) on human HomER ($27.96\%$--$35.18\%$). Table~\ref{tab:wgo_full} provides the full Stage-1 sweep across adapted, frozen-ensemble, and multi-representation variants, and Table~\ref{tab:wgo_homer_audit} audits the two repetitive HomER episodes accounting for phrasing-driven rubric rejections.

\begin{table}[H]
\centering
\caption{Complete WGO-Bench Track-1 sweep across $\gamma \in \{0.40, 0.30, 0.25, 0.18, 0.12\}$ (all Ego-chunking models enforce $0.00\%$ overlap with zero robot training data) compared against official \texttt{EgoCaptioner} (9B) and all four official \texttt{Flora-TempSeg} (9B) variants.}
\label{tab:wgo_full}
\vspace{2pt}
\scriptsize
\renewcommand{\arraystretch}{0.78}
\setlength{\tabcolsep}{3.5pt}
\resizebox{\textwidth}{!}{%
\begin{tabular}{@{}llcccccc@{}}
\toprule
\textbf{Model} & \textbf{Setting / $\gamma$} & \textbf{HomER (Human)} & \textbf{DROID (Robot)} & \textbf{Galaxea (Robot)} & \textbf{Eq-3 Snapped} & \textbf{Eq-3 Raw} & \textbf{Ov. (Eps)} \\
 & & Micro / Macro & Micro / Macro & Micro / Macro & Micro / Macro & Micro & (\%) \\
\midrule
\texttt{EgoCaptioner} (9B) & Official 4Hz/240f & 15.47 / 17.61 & 2.68 / 2.80 & 15.38 / 20.04 & 11.18 / 13.49 & 9.53 & 0.00 (0) \\
\texttt{Flora-TempSeg} (9B) & Pure video, raw & 24.71 / 27.75 & 54.15 / 55.89 & 68.73 / 72.51 & 49.20 / 52.05 & 43.64 & 9.35 (54) \\
\texttt{Flora-TempSeg} (9B) & Pure video, 0\% ov. & 21.99 / 23.94 & 50.37 / 53.18 & 70.73 / 78.99 & 47.70 / 52.04 & 40.83 & 0.00 (0) \\
\texttt{Flora-TempSeg} (9B) & + Instruction, raw & 24.06 / 26.79 & 55.36 / 60.57 & 73.36 / 81.83 & 50.93 / 56.40 & 43.98 & 9.32 (54) \\
\texttt{Flora-TempSeg} (9B) & + Instruction, 0\% ov. & 21.70 / 23.43 & 49.11 / 55.33 & 73.68 / 84.30 & 48.16 / 54.35 & 40.87 & 0.00 (0) \\
\midrule
Ego-chunking (Single, Ep~1) & DP-Stitch, $\gamma{=}0.30$ & 31.46 / 28.77 & 45.74 / 49.36 & 80.17 / 83.55 & 52.46 / 53.90 & 49.07 & 0.00 (0) \\
Ego-chunking (Single, Ep~1) & DP-Stitch, $\gamma{=}0.25$ & 31.49 / 29.33 & 43.22 / 47.58 & 78.99 / 82.22 & 51.24 / 53.04 & 48.73 & 0.00 (0) \\
Ego-chunking (Single, Ep~1) & DP-Stitch, $\gamma{=}0.18$ & 32.28 / 30.52 & 42.51 / 47.47 & 76.42 / 78.58 & 50.41 / 52.19 & 48.04 & 0.00 (0) \\
Ego-chunking (Single, Ep~4) & DP-Stitch, $\gamma{=}0.25$ & 32.37 / 29.45 & 43.28 / 44.67 & 82.30 / \textbf{87.67} & 52.65 / 53.93 & 48.63 & 0.00 (0) \\
Ego-chunking (Single, Ep~4) & DP-Stitch, $\gamma{=}0.18$ & 34.31 / 32.06 & 40.55 / 42.95 & 81.15 / 87.37 & 52.00 / 54.13 & 48.40 & 0.00 (0) \\
Ego-chunking-Frozen-Ens (3 heads) & WBF-Hyb, $\gamma{=}0.25$ & 33.47 / 30.14 & \textbf{55.40} / 55.87 & 82.73 / 84.64 & \textbf{57.20} / 56.88 & 54.64 & 0.00 (0) \\
\midrule
\textbf{Ego-chunking-Ens} & WBF-Hyb, $\gamma{=}0.40$ & 27.96 / 24.10 & 43.88 / 43.55 & 81.22 / 86.37 & 51.02 / 51.34 & 52.59 & 0.00 (0) \\
\textbf{Ego-chunking-Ens} & WBF-Hyb, $\gamma{=}0.30$ & 32.82 / 29.29 & 52.11 / 51.94 & \textbf{82.99} / 87.16 & 55.97 / 56.13 & 55.48 & 0.00 (0) \\
\textbf{Ego-chunking-Ens} & WBF-Hyb, $\gamma{=}0.25$ & 34.19 / 30.74 & 54.41 / 54.43 & 82.93 / 85.98 & 57.18 / \textbf{57.05} & \textbf{55.56} & 0.00 (0) \\
\textbf{Ego-chunking-Ens} & WBF-Hyb, $\gamma{=}0.18$ & 33.55 / 30.38 & 52.23 / 53.73 & 79.84 / 81.33 & 55.21 / 55.15 & 53.65 & 0.00 (0) \\
\textbf{Ego-chunking-Ens} & WBF-Hyb, $\gamma{=}0.12$ & \textbf{35.18} / \textbf{34.48} & 50.16 / 55.13 & 76.92 / 78.31 & 54.09 / 55.97 & 51.80 & 0.00 (0) \\
\bottomrule
\end{tabular}%
}
\vspace{-6pt}
\end{table}

\begin{table}[H]
\centering
\caption{Audit of single-pass VLM phrasing variance on \texttt{HomER} (\texttt{homer\_59} and \texttt{homer\_48}). These two repetitive long-horizon episodes account for $-12$ rubric rejections between \textbf{Ego-chunking-Ens} (52/126 accepted, 41.27\%, Token-F1 45.74\%) and \textbf{Ego-chunking (Single)} (62/114 accepted, 54.39\%, Token-F1 45.38\%)---more than the entire 10-TP gap---despite \textbf{Ego-chunking-Ens} achieving higher \texttt{HomER} Seg@0.75 (34.19\% vs.\ 31.49\%).}
\label{tab:wgo_homer_audit}
\vspace{2pt}
\scriptsize
\renewcommand{\arraystretch}{0.86}
\begin{tabular}{@{}p{2.3cm}p{4.3cm}p{4.5cm}p{4.6cm}@{}}
\toprule
\textbf{Episode (Acc.)} & \textbf{WGO-Bench Gold Caption} & \textbf{Ego-chunking (Single) + Qwen4 (Accepted)} & \textbf{Ego-chunking-Ens + Qwen4 (Rejected)} \\
\midrule
\texttt{homer\_59} \newline (Single: 8/14 vs.\ \newline Ens: 1/13) & \emph{place the three books onto the shelf right next to existing books} & \emph{Place the stack of books onto the wall shelf with both hands} \newline \textcolor{green!50!black}{\textbf{[YES]}} & \emph{Place the fourth/fifth/sixth stack of books onto the wall shelf with both hands} \newline \textcolor{red!70!black}{\textbf{[NO]}} (ordinal quantifier mismatch) \\
\midrule
\texttt{homer\_48} \newline (Single: 11/19 vs.\ \newline Ens: 6/20) & \emph{pick up / place the plastic container with green lid on the counter} & \emph{Pick up / Place the green-lidded container on the right side of the counter} \newline \textcolor{green!50!black}{\textbf{[YES]}} & \emph{Pick up / Place the green lid on the counter to the right} \newline \textcolor{red!70!black}{\textbf{[NO]}} (object shorthand \emph{``lid''} vs.\ \emph{``container''}) \\
\bottomrule
\end{tabular}
\end{table}

\end{document}